\documentclass[a4paper,fleqn]{cas-sc}

\usepackage[authoryear]{natbib}
\usepackage{xcolor}
\usepackage{tabularx}
\usepackage{afterpage}
\usepackage{xltabular}
\usepackage{adjustbox}
\usepackage{float}
\usepackage{graphicx}

\makeatletter
\def\LT@makecaption#1#2#3{\LT@mcol\LT@cols c{\hbox to\z@{\hss\parbox[t]{\textwidth}{%
  \rightskip=0pt\sffamily\small\textbf{#2}\par #3\par\vskip4pt}\hss}}}
\makeatother
\newcolumntype{Y}{>{\raggedright\arraybackslash}X}
\newcolumntype{P}[1]{>{\raggedright\arraybackslash}p{#1}}

\def\tsc#1{\csdef{#1}{\textsc{\lowercase{#1}}\xspace}}
\tsc{WGM}
\tsc{QE}

\ExplSyntaxOn
\cs_gset:Npn \__first_footerline:
  { \group_begin: \small \sffamily \__short_authors: \group_end: }
\ExplSyntaxOff

\begin{document}
\let\WriteBookmarks\relax
\renewcommand{\topfraction}{.95}
\renewcommand{\bottomfraction}{.9}
\renewcommand{\textfraction}{.05}
\renewcommand{\floatpagefraction}{.75}

\shorttitle{SuperVISOR: Visibility-Masked Pose-Heatmap Pretraining for Isolated ASL Recognition}

\shortauthors{W. Barańczyk et~al.}

\title [mode = title]{SuperVISOR: Visibility-Masked Pose-Heatmap Pretraining for Isolated American Sign Language Recognition}

\author[1]{Wiktor Barańczyk}[orcid=0009-0007-9377-0950]
\ead{wiktor.baranczyk01@gmail.com}
\credit{Conceptualization, Methodology, Software, Validation, Formal analysis, Investigation, Data curation, Writing – review and editing}

\author[1]{Paweł Kapusta}[orcid=0000-0002-3527-7208]
\cormark[1]
\ead{pawel.kapusta@p.lodz.pl}
\credit{Conceptualization, Methodology, Writing – original draft, Writing – review and editing, Resources, Data curation, Investigation, Formal analysis, Validation, Software, Supervision}
\cortext[1]{Corresponding author}

\author[1]{Piotr Duch}[orcid=0000-0003-0656-1215]
\ead{piotr.duch@p.lodz.pl}
\credit{Conceptualization, Methodology, Visualization, Writing – review and editing, Resources, Formal analysis, Validation, Supervision}

\affiliation[1]{organization={Lodz University of Technology},
            addressline={Stefanowskiego 18},
            city={Łodź},
            postcode={90-537},
            state={Lodzkie},
            country={Poland}}

\begin{abstract}
Isolated sign language recognition (ISLR) maps a single-sign video to a closed-vocabulary gloss. Strong RGB recognisers rely on web corpora of hundreds to thousands of hours, motivating skeleton inputs. We show that far less pretraining suffices for an RGB-only model with a carefully designed loss. Our baseline, VISOR (VIdeo ISOlated-sign Recogniser), is a Hiera-B video transformer fine-tuned from Kinetics-400; SuperVISOR adds pose supervision with a visibility mask. To obtain SuperVISOR, the VISOR encoder and a lightweight decoder regress dense Gaussian heatmaps of 49 MediaPipe landmarks on unlabelled clips across four datasets and three sign languages, excluding target validation and test splits (71,278 clips, 59 hours). A binary visibility mask recording detection availability excludes missing detections from the loss, while the encoder receives complete RGB clips. Under a fixed setup, signer-independent ASL Citizen test Rec@1 is 82.91\% for VISOR, 83.13\% after unmasked pretraining and 84.93\% for SuperVisor (Rec@5 97.53\%), showing the gain comes from masking. Using one RGB clip without a pose estimator at inference, SuperVisor leads its ASL Citizen tier (exceeding SignReGraph at 82.31\%, VISOR alone accounts for 0.60 of the 2.62-point margin). Fine-tuned further from ASL Citizer SuperVISOR reaches 62.86\% per-instance top-1 on complete WLASL2000 and 86.24\% on relabelled WLASL1573, showing this 23.38-point gap reflects gloss label inconsistency.
\end{abstract}


\maketitle

\section{Introduction}\label{sec:intro}

Sign languages are complete natural languages with their own phonology, morphology and syntax, and they are the primary languages of many Deaf communities \citep{stokoe1960sign,bragg2019sign}.
Nevertheless, language technologies for signed languages lag far behind those for spoken and written languages \citep{mutlu2026overview}.
Recognising individual signs from video is one of the most direct ways to close part of this gap.
It enables dictionary look-up by signing rather than by an English gloss, a use case that motivated the ASL Citizen dataset \citep{desai2023asl}; it supports educational applications \citep{starner2023popsign} and the semi-automatic annotation of sign language corpora \citep{lea2026bootstrapping}; and isolated-sign models can provide lexical representations for continuous recognition and translation pipelines \citep{Adaloglou_2022,zuo2023nla,zuo2024onlinecontinuoussignlanguage}.

\begin{figure}[pos=!tbp]
  \centering
  \includegraphics[width=\linewidth]{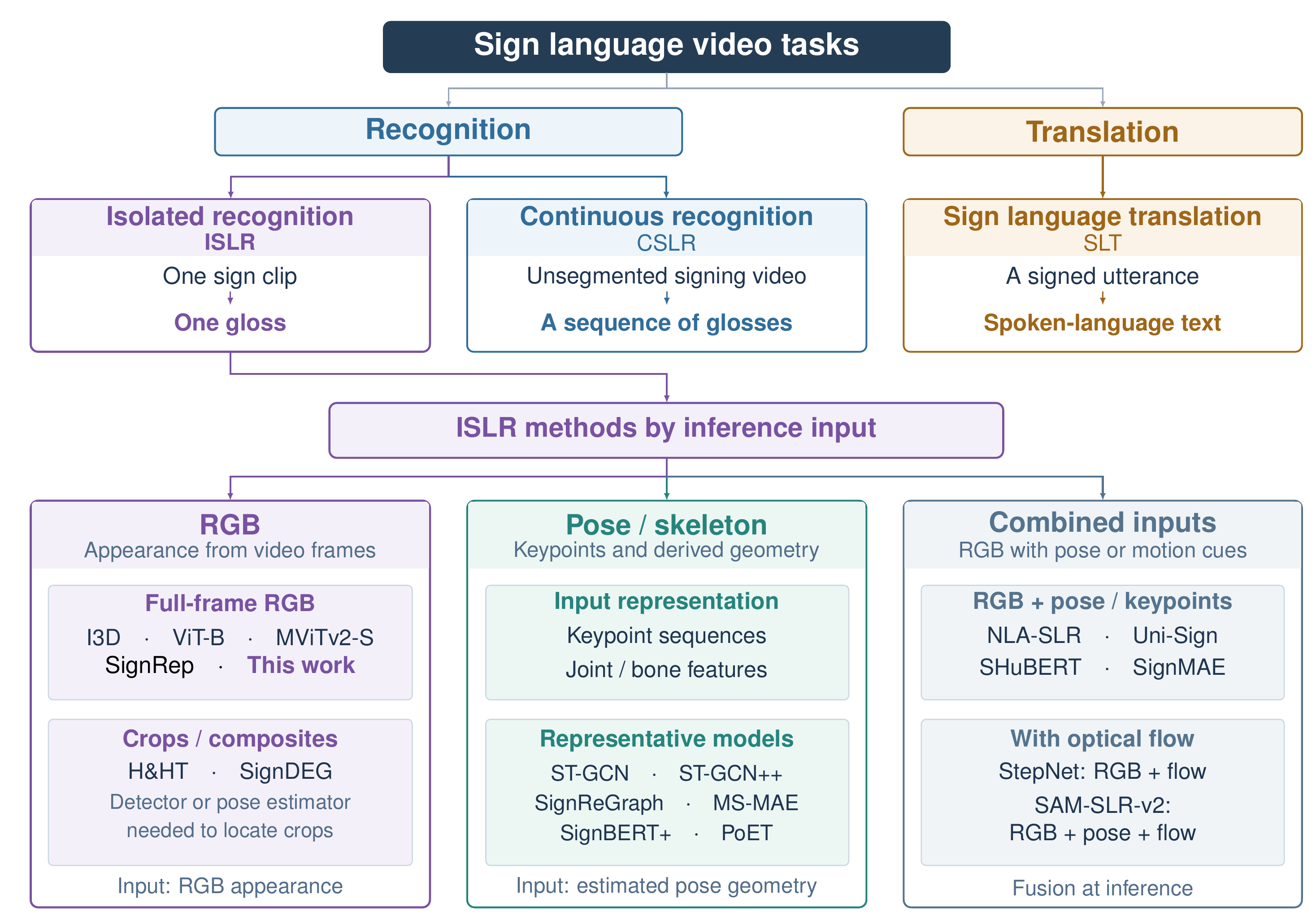}
  \caption{Sign language tasks and representative families of isolated sign language recognition (ISLR) methods. ISLR maps one sign clip to one gloss, continuous sign language recognition (CSLR) maps unsegmented video to a gloss sequence, and sign language translation (SLT) produces spoken-language text. The lower hierarchy groups selected ISLR configurations by their inputs at inference: RGB, pose/skeleton, or combined representations. RGB crops and composites remain RGB inputs, although their extraction can require a detector or pose estimator. Pose/skeleton denotes estimated keypoints and derived geometry. SuperVISOR belongs to the RGB family: pose heatmaps supervise pretraining, while inference uses a complete RGB clip without a pose estimator or decoder. The examples identify the listed configurations; other variants may use different inputs.}
  \label{fig:intro-tasks-methods}
\end{figure}

This paper addresses isolated sign language recognition (ISLR) for American Sign Language (ASL) (Fig.~\ref{fig:intro-tasks-methods}).
In ISLR, the input is a video clip that is assumed to contain exactly one sign, and the output is a label from a closed vocabulary of glosses; performance is reported as top-$k$ accuracy \citep{li2020word,desai2023asl}.
Unlike continuous sign language recognition (CSLR), which must also resolve sign boundaries and co-articulation \citep{koller2020quantitative,camgoz2020sign}, and sign language translation (SLT), which must model grammar and meaning beyond the lexical level \citep{camgoz2018neural}, ISLR isolates the fundamental question of how well a visual model can discriminate lexical signs.
It is therefore a common setting for evaluating sign-specific visual representations \citep{sandoval2023self,wong2025signrep,gueuwou2025shubert}.

Three properties make ISLR difficult.
First, signs are fine-grained: lexical contrasts are carried by handshape, location and movement \citep{stokoe1960sign,caselli2017asllex,bragg2019sign}, along with non-manual components such as facial expression \citep{bragg2019sign}, so two distinct signs may differ only in a small hand configuration occupying a few pixels of a full-body frame.
Second, models must generalise to signers not seen during training, which ASL Citizen enforces with a signer-disjoint split \citep{desai2023asl}.
Finally, labelled data are highly limited relative to the vocabulary size, with about seven training videos per gloss in the original WLASL2000 split \citep{li2020word,mo2025improving} and about fifteen per sign in ASL Citizen \citep{desai2023asl}.

Pretraining has emerged as a primary strategy to mitigate label scarcity.
Controlled studies show that sign-domain video helps when paired with appearance-discarding targets such as HOG descriptors or pose-derived priors rather than raw pixel reconstruction \citep{sandoval2023self,wong2025signrep}, and supervised transfer across sign datasets consistently boosts WLASL2000 \citep{ovodov2025logos,batnasan2025head}.
On larger benchmarks such as ASL Citizen, however, generic video pretraining is already strong and cross-dataset supervised transfer adds only a modest gain \citep{batnasan2025head}.
Meanwhile, the strongest recent RGB representations rely on web corpora spanning roughly a thousand to several thousand hours, including YouTube-SL-25 for SignRep \citep{tanzer2025youtubesl25,wong2025signrep} and YouTube-ASL for SHuBERT and SignDEG \citep{uthus2023youtube,gueuwou2025shubert,hu2026signdino}.
The high computational cost and memory footprint of such RGB pipelines are a primary motivation for skeleton-based recognisers \citep{vu2026signregraph}.
Whether generic or sign-specific pretraining is preferable, which pretext objective best exploits sign video, and how much sign video is actually needed therefore remain open questions (Section~\ref{sec:rw-pretrain}).

This paper asks how little sign-specific pretraining an RGB recogniser needs and what makes such pretraining effective.
Our starting point is VISOR (VIdeo ISOlated-sign Recogniser), a Hiera-B video transformer fine-tuned directly from its public Kinetics-400 checkpoint, which already exceeds the strongest previously published results in the same protocol tier on ASL Citizen (Section~\ref{sec:rw-data}), both for skeleton-based models (SignReGraph; \citealp{vu2026signregraph}) and for RGB models (SignRep; \citealp{wong2025signrep}).
On top of VISOR we add a deliberately small pose-supervised pretraining stage on unlabelled video from existing datasets.
Because pose-derived targets inherit the failures of the estimator that generates them, such as hands lost during fast motion, several pretraining methods exclude missing or low-confidence keypoints from their loss \citep{hu2023signbertplus,zhao2024masa,mo2025improving,wong2025signrep,hu2026signdino}.
To our knowledge, none of these works quantifies how this choice affects downstream recognition (Section~\ref{sec:rw-position}); in our experiments, it determines whether sign-specific pretraining yields any measurable gain over Kinetics-400.

To test this, we introduce SuperVISOR: we pair the VISOR encoder with a lightweight spatio-temporal decoder and pretrain it on unlabelled sign videos to regress dense 2D Gaussian heatmaps for 49 hand, arm, shoulder, and facial landmarks extracted with MediaPipe Holistic \citep{lugaresi2019mediapipe}, evaluating the loss only on detected landmarks. The prefix marks both additions to VISOR: pose supervision and the visibility mask.
At inference, both the pose estimator and decoder are discarded, so SuperVISOR has exactly the architecture and cost of VISOR and processes a single RGB clip in one forward pass
The contributions of this paper are:

\begin{itemize}
\item \textbf{A small sign-specific pretraining stage is sufficient for a strong RGB recogniser.} Turning VISOR into SuperVISOR requires pretraining on only 71,278 unlabelled clips (about 59 hours) drawn from four existing datasets across three sign languages, without using any web-scale sign corpus and substantially improves downstream recognition.

\item \textbf{The visibility mask is the decisive element for pretraining efficacy.} With the backbone, pretraining corpus, schedule, and fine-tuning recipe fixed, unmasked heatmap regression differs from VISOR by only 0.22 points (82.91\% to 83.13\%, inconclusive in a single run), whereas excluding missing pose detections from the loss (SuperVISOR) raises Rec@1 by a further 1.80 points to 84.93\% (paired McNemar test, $p < 0.001$; Section~\ref{sec:res-ablation}).

\item \textbf{Temporal-length robustness and state-of-the-art Tier~1 results on ASL Citizen.} With interpolated temporal positional embeddings, VISOR's Rec@1 stays within a 0.93-point spread across 32, 48, and 64 frames. At 48 frames, SuperVISOR, a standalone single-clip RGB recogniser, achieves 97.53\% Rec@5 alongside 84.93\% Rec@1 on the official signer-independent test split (32,941 videos), setting the highest Tier~1 result reported to date without a pose estimator at inference.

\item \textbf{State-of-the-art transfer results on WLASL2000 and WLASL1573.} Fine-tuned from the ASL Citizen model, single-clip SuperVisor reaches 62.86\% per-instance Rec@1 on the complete 2,878-video WLASL2000 test split -- the highest single-clip result among RGB models trained with ASL Citizen labels (Tier~1L, +1.05 points over H\&HT-Q/32) and above seven of nine multi-view or multi-modal Tier~2 methods. On the relabelled WLASL1573 variant \citep{batnasan2025head}, the same initialisation reaches 86.24\% Rec@1 (+3.83 points over prior work), showing that the 23.38-point gap between variants stems from inconsistent gloss labels rather than recogniser capacity (Sections~\ref{sec:rw-data} and~\ref{sec:res-wlasl}).
\end{itemize}

The remainder of the paper is organised as follows.
Section~\ref{sec:related} reviews datasets, evaluation protocols, recognition architectures, and pretraining strategies, and positions our approach.
Section~\ref{sec:architecture} details VISOR and the visibility-masked pretraining objective that turns it into SuperVISOR.
Section~\ref{sec:augmentation} describes the experimental setup, Section~\ref{sec:results} presents the empirical results and state-of-the-art comparisons, and Sections~\ref{sec:discussion} and~\ref{sec:conclusion} discuss limitations and conclude the paper.

\section{Related Works}\label{sec:related}

\subsection{Datasets and protocols}\label{sec:rw-data}

\paragraph{WLASL}
WLASL \citep{li2020word} contains about 21,000 videos of 2,000 ASL glosses performed by 119 signers, collected from sign language websites and online video, with varied backgrounds and lighting.
The original split contains 14,289 training, 3,916 validation and 2,878 test videos for the full vocabulary (WLASL2000) \citep{zuo2023nla,mo2025improving}, with nested subsets of 100, 300 and 1,000 glosses \citep{li2020word}.
The samples of each gloss are divided 4:1:1 rather than by signer \citep{li2020word}, so test signers may also appear in training \citep{desai2023asl}.
Most published ISLR results for ASL are reported on WLASL2000 (Table~\ref{tab:sota-wlasl}), which is why we include it as a secondary benchmark.
Two properties of the dataset, however, limit the comparability of these results.

The first limitation is video availability.
WLASL is distributed primarily as links to online videos, and some of them become unavailable over time \citep[Sec.~6]{neidle-etal-2022-resources}.
The official repository acknowledges this decay and allows researchers to request the missing videos directly from the maintainers.\footnote{\url{https://github.com/dxli94/WLASL}, accessed November 2026.}
Consequently, a copy downloaded from public links alone may be smaller than the official split by an amount depending on the download date, and because papers usually restate the official split sizes rather than the exact number of test videos evaluated, test-set completeness is rarely verifiable.

The second limitation is label quality.
The original gloss labels are known to be inconsistent: some glosses denote the same sign, while others incorrectly group distinct signs together \citep{neidle2022wlasl,neidle-etal-2022-resources,batnasan2025head}.
Revised, consistent gloss labels covering 19,672 WLASL videos \citep{neidle-etal-2022-resources} have given rise to cleaner relabelled subsets, such as 1,535 classes \citep{sandoval2023self} and WLASL1573 / WLASL1518 \citep{batnasan2025head}, whose results are substantially higher and not directly comparable to WLASL2000 (e.g., H\&HT-Q/32 rises from 61.81\% single-crop on WLASL2000 to 82.41\% on WLASL1573; \citealp{batnasan2025head}).

\paragraph{ASL Citizen}
ASL Citizen \citep{desai2023asl} contains 83,399 videos of 2,731 signs recorded by 52 consenting signers via webcams in everyday settings, with vocabulary drawn from the ASL-LEX lexical database \citep{caselli2017asllex}.
Its official partition is signer-disjoint (Section~\ref{sec:setup-data}), and recognition accuracy has been shown to vary across signer demographics \citep{atwell2024studying}.
The task is framed as dictionary retrieval and evaluated by recall at rank $k$ (Rec@$k$), mean reciprocal rank, and discounted cumulative gain.

\paragraph{Other datasets}
Other isolated-sign benchmarks include MS-ASL (1,000 web-sourced ASL signs; \citealp{joze2019msasl}), AUTSL (Turkish Sign Language; \citealp{sincan2020autsl}), Slovo and Logos (Russian Sign Language; \citealp{kapitanov2023slovo,ovodov2025logos}), LSA64 (Argentinian Sign Language; \citealp{ronchetti2016lsa64}), and the ASL datasets Sem-Lex and PopSign \citep{kezar2023semlex,starner2023popsign}.
Beyond isolated signs, pretraining increasingly draws on continuous translation corpora: RWTH-PHOENIX-Weather~2014T \citep{camgoz2018neural}, How2Sign \citep{duarte2021how2sign}, OpenASL \citep{shi2022openasl}, YouTube-ASL (984 hours; \citealp{uthus2023youtube}), YouTube-SL-25 (about 3,200 hours across more than 25 sign languages; \citealp{tanzer2025youtubesl25}), BOBSL \citep{albanie2021bobsl}, and the Chinese CSL-News corpus (1,985 hours; \citealp{li2025unisign}).

\paragraph{Why protocol details matter}
Reported numbers on the same benchmark are often obtained under varying protocols, and the resulting differences can easily exceed the algorithmic gaps between methods:
\begin{itemize}
\item \emph{Vocabulary and labels.} Subsets, relabelled versions, and custom splits alter the task --- for example, a WLASL2000 result using 8,634 test videos instead of 2,878 \citep{cheng2026phonssm}, or an ASL Citizen 70/15/15 signer re-split \citep{lea2026bootstrapping}.
\item \emph{Evaluation split.} At least one result is reported on the validation split \citep{nguyen2025signbart}.
\item \emph{Data availability.} For link-distributed benchmarks such as WLASL (above), shrinking downloads and unstated test-video counts mean nominal protocol matches may evaluate different test sets.
\item \emph{Inference.} Ensembles, multi-crop testing, and additional modalities at inference raise accuracy; on WLASL2000, three-crop testing adds 0.21 points to NLA-SLR and 1.01 points to H\&HT-Q/32 \citep{zuo2023nla,batnasan2025head}.
\item \emph{Extra labelled sign data.} Some methods train jointly or in an intermediate stage on additional labelled sign data \citep{ovodov2025logos,batnasan2025head}. Extra data from the target sign language provide a stronger form of supervision than cross-lingual data because the datasets may share exact vocabulary rather than only general visual properties of signing.
\item \emph{Metric.} WLASL results are reported as per-instance (P-I) or per-class (P-C) accuracy, which typically differ by two to three points for the same model \citep{wong2025signrep,li2025unisign,hu2026signdino}.
\item \emph{Data overlap.} Web-video pretraining can overlap with web-sourced test sets. SignRep removes WLASL video identifiers \citep{wong2025signrep}, and SHuBERT and SignDEG remove OpenASL overlaps and exclude MS-ASL \citep{gueuwou2025shubert,hu2026signdino}, 38.2\% of whose test set appears in YouTube-ASL \citep{gueuwou2025shubert}. Systematic verification of signer disjointness between web-scraped pretraining corpora and ASL Citizen or WLASL test splits remains absent from the literature.
\end{itemize}

To keep comparisons fair, we group results into four tiers throughout this paper, with a variant Tier~1L for methods using extra labelled sign data.
This separates training supervision (Tier~1 vs.\ Tier~1L) from inference complexity (Tier~1 / Tier~1L vs.\ Tier~2):
\begin{itemize}
\item \emph{Tier~1} uses the official split and full vocabulary (ASL Citizen v1 or original WLASL2000), a standalone model, one input modality, and a single test clip, trained with sign labels solely from the target training split. Unlabelled pretraining data (including raw target training videos) are allowed. A single network combining anatomical crops of the same RGB video in one forward pass counts as one model; averaging predictions across spatial or temporal views at test time is multi-crop testing and belongs to Tier~2. 
Where a standalone single-modality method publishes only a multi-clip single-stream score (e.g.\ SignReGraph's 10-clip evaluation in its authors' released code), we retain it conservatively in Tier~1 or Tier~1L with its clip count noted rather than excluding it from single-stream comparison.
\item \emph{Tier~1L} retains the inference constraints of Tier~1 (standalone model, one input modality, single clip) but uses extra labelled sign data during training (supervised pretraining, co-training, or caption/translation supervision); the tables identify the extra data used.
\item \emph{Tier~2} covers results that add computation or inputs at inference regardless of supervision: ensembles of separately trained models, multi-crop or test-time augmentations, or multiple modalities at inference (e.g., RGB and pose).
\item \emph{Tier~3} covers modified protocols: subsets, relabelled or re-split data, frozen-encoder embedding retrieval, and zero- or few-shot evaluation.
\item \emph{Tier~4} covers results whose protocol cannot be determined from the paper.
\end{itemize}
Results are ranked only within a tier (ranking Tier~1L separately from Tier~1).
Sharing a tier reflects label-supervision and inference rules rather than equal compute, parameter counts, or training recipes.
Cross-tier comparisons are therefore descriptive only: a Tier~1 result exceeding Tier~1L or Tier~2, or Tier~1L exceeding Tier~2, is noted as such, but the reverse is not used to rank methods.

\subsection{Recognition architectures}\label{sec:rw-arch}

\paragraph{From frame-level CNNs to spatio-temporal networks}
WLASL baselines established why spatio-temporal convolutional networks became the default for RGB ISLR: a frame-level CNN with a recurrent head reached 8.44\% top-1 on WLASL2000, whereas a Kinetics-pretrained I3D network \citep{carreira2017quo} reached 32.48\% \citep{li2020word} and provides the official RGB baseline on ASL Citizen (63.10\% Rec@1; \citealp{desai2023asl}).
Later convolutional models attended explicitly to the hands --- StepNet via part-level spatio-temporal context on a TSM backbone \citep{shen2024stepnet} and HMA via a parametric hand-model prior on hand crops \citep{hu2021hma}, though their best WLASL2000 scores rely on fusing additional streams (optical flow or full-frame RGB) at inference.

\paragraph{Pose-based models}
Skeleton-based models address the appearance variation and computational cost of RGB models \citep{vu2026signregraph}, processing off-the-shelf keypoints with graph convolutions, including dynamic graphs \citep{yan2018stgcn,jiang2021sam,hu2024dsta}, or transformers \citep{bohacek2022spoter}.
SignReGraph adds feature-computed dynamic edges to the skeleton graph and trains an auxiliary branch, jointly with classification, to reconstruct keypoint frames or hands zeroed out during augmentation \citep{vu2026signregraph}.
Pose models are compact and insensitive to background and clothing (0.45M parameters for ST-GCN vs.\ 25M for I3D on ASL Citizen; \citealp{gueuwou2025shubert,hu2026signdino}), but their accuracy is bounded by keypoint estimator failures and discarded fine handshape or facial detail, leading to large benchmark shifts (e.g., a reproduced ST-GCN++ reaches 70.67\% on ASL Citizen vs.\ 41.70\% on WLASL2000; \citealp{mo2025improving}; Section~\ref{sec:res-wlasl}).

\paragraph{Multi-stream and hybrid models}
A third line of work fuses modalities at inference: SAM-SLR ensembles keypoint, RGB, optical-flow and depth-derived streams \citep{jiang2021sam,jiang2021samv2}, NLA-SLR pairs RGB video and keypoint heatmaps with language-aware label smoothing \citep{zuo2023nla}, and self-supervised pose models are frequently fused late with RGB backbones \citep{hu2021signbert,hu2023signbertplus,zhao2023best} (e.g., raising SignBERT+ on WLASL2000 from 48.85\% to 55.59\%; \citealp{hu2023signbertplus}).
Because they require multiple modalities at inference, we classify such results as Tier~2.

\paragraph{Transformers and region-focused inputs}
Video transformers such as TimeSformer, MViTv2, Video Swin and Hiera \citep{bertasius2021timesformer,li2022mvitv2,liu2022videoswin,ryali2023hiera} are now widely used RGB backbones \citep{novopoltsev2023finetuning,kvanchiani2024training,ovodov2025logos,wong2025signrep}.
To increase the effective resolution of small articulators, region-focused RGB models extract anatomical crops at inference: H\&HT feeds a composite of full-frame and MediaPipe head/hand crops to a ViT \citep{batnasan2025head}, while SHuBERT and SignDEG (initially released as SignDino) encode hand and face crops with image foundation models --- a DINOv2 encoder further pretrained on sign-video crops in SHuBERT (which also adds a body-pose stream) and a frozen DINOv3 encoder in SignDEG \citep{oquab2024dinov2,simeoni2025dinov3} --- before temporal modelling with a transformer \citep{gueuwou2025shubert,hu2026signdino}.
All require a detector or pose estimator at inference.

\paragraph{Language models and foundation models}
Recent methods attach sign encoders to language-model decoders pretrained on captioned sign video, Uni-Sign using an mT5 decoder pretrained on CSL-News and YouTube-ASL \citep{li2025unisign}, followed by skeleton-based Geo-Sign, Sigma and LA-Sign \citep{fish2025geosign,pu2025sigma,pu2026lasign}.
Caption supervision places these models in Tier~1L, or Tier~2 when pose and RGB are combined at inference \citep{li2025unisign}.
General-purpose vision-language models remain far from usable zero-shot, reaching at most 24.4\% open-vocabulary (32.3\% with all 300 candidate glosses prompted) on WLASL300 \citep{javorek2026sign}.

\subsection{Pretraining strategies}\label{sec:rw-pretrain}

Most ISLR models are pretrained before target-dataset fine-tuning.
Here, an \emph{established} effect means one demonstrated by a controlled ablation fixing architecture, fine-tuning recipe, and evaluation protocol; cross-paper comparisons are suggestive only.

\paragraph{Generic image and video pretraining}
Supervised Kinetics pretraining \citep{kay2017kinetics} was the standard initialisation for RGB models \citep{li2020word,albanie2020bsl1k}, followed by self-supervised masked pixel reconstruction (VideoMAE, VideoMAE~V2, Hiera-MAE; \citealp{tong2022videomae,wang2023videomaev2,ryali2023hiera}) and masked feature prediction (MaskFeat; \citealp{wei2022maskfeat}).
Frozen generic features carry little lexical signal (0.25\% nearest-neighbour Rec@1 on ASL Citizen for Kinetics Hiera-MAE; \citealp{wong2025signrep}), but fine-tuning changes the picture sharply: a generically pretrained VideoMAE~V2 ViT-B reaches 79.10\% on ASL Citizen versus 41.80\% on WLASL2000 \citep{batnasan2025head}, while within MViTv2, Kinetics MaskFeat and supervised Kinetics perform similarly on WLASL2000 (56.37\% vs.\ 57.17\%; \citealp{kvanchiani2024training}).

\paragraph{Supervised transfer from other sign data}
Supervised pretraining on large labelled sign corpora, even across sign languages, is the most consistently documented gain on WLASL2000 (Logos and H\&HT keep model and fine-tuning fixed):
\begin{itemize}
\item Logos (Russian Sign Language) raises MViTv2-S from 60.88\% to 65.57\% fine-tuned and 66.82\% co-trained \citep{ovodov2025logos}.
\item Chaining Russian Sign Language and AUTSL raises Video Swin-T from 44.58\% to 58.51\% \citep{novopoltsev2023finetuning}.
\item BSL-1K raises I3D from 40.85\% to 46.82\% under sliding-window testing \citep{albanie2020bsl1k}.
\item Supervised ASL Citizen pretraining raises ViT-B from 41.80\% to 58.90\% on WLASL2000 \citep{batnasan2025head}.
\end{itemize}
Transfer is asymmetric: supervised WLASL2000 pretraining adds only 2.11 points on ASL Citizen (79.10\% to 81.21\%) for the same ViT-B \citep{batnasan2025head}, and Logos shows that transferred knowledge resides in visual features rather than shared labels \citep{ovodov2025logos}.
Under our taxonomy, all such models use extra labelled sign data (Tier~1L or Tier~2).

\paragraph{Self-supervised pretraining on sign video}
Self-supervised pretraining avoids gloss labels and scales to larger corpora:
\begin{itemize}
\item \emph{Pose-based models.} Masked keypoint modelling \citep{hu2021signbert,hu2023signbertplus,zhao2023best,zhao2024masa} and predictive coding \citep{selvaraj2022openhands} are effective; several methods pretrain on unlabelled target/related training splits (a practice we follow) and down-weight or exclude low-confidence keypoints in the loss \citep{hu2023signbertplus,zhao2024masa,zhou2025mslu}.
\item \emph{RGB video.} \citet{sandoval2023self} compare four objectives across Kinetics, OpenASL, sequential Kinetics-then-OpenASL, and mixed pretraining. MaskFeat (HOG targets) gains strongly from OpenASL whereas OpenASL-only VideoMAE lags Kinetics; sequential Kinetics-then-sign is best for both masked objectives while mixing is never best. On original WLASL2000 labels, however, two-stage MaskFeat and supervised Kinetics perform nearly identically (52.83\% vs.\ 52.43\%; \citealp[Tab.~4]{sandoval2023self}).
\item \emph{Pose-derived targets for an RGB model.} SignRep initialises Hiera-B from Kinetics MAE and pretrains on YouTube-SL-25 (exact portion used unstated) to regress pose priors (keypoints, joint angles, distances) from masked inputs with extra regularisation. On WLASL2000, sign-video pixel MAE improves on Kinetics MAE by 5.7 points, and the full SignRep objective adds a further 2.7 points \citep{wong2025signrep}.
\item \emph{In-domain masked autoencoding.} SignMAE pretrains on WLASL videos (split unstated) with hand-guided masking, raising its video stream from 48.51\% without pretraining to 55.77\% \citep{xie2026signmae}.

\item \emph{Multi-stream crop features.} SHuBERT \citep{gueuwou2025shubert} predicts clustered hand, face, and body features on YouTube-ASL (replacing OpenASL overlaps from YouTube-SL-25). Pretrained on the same split, SignDEG \citep{hu2026signdino} applies temporal self-distillation to frozen DINOv3 crop features plus two geometric objectives supervised by WiLoR (discarded at inference): an intermediate layer predicts hand-model targets (latents, MANO articulation, and 3D joints), and the final layer matches cross-video frame-similarity relations derived from them, raising ASL Citizen Rec@1 in matched controls from 64.2\% to 70.4\% \citep[Tab.~6]{hu2026signdino}.
\end{itemize}

\paragraph{Pose supervision for RGB models}
Using pose targets to supervise an RGB encoder during pretraining, rather than as a test-time input, encourages attention to the articulators while keeping inference detector-free.
Beyond SignRep and SignDEG above, BSL-1K distils pose information into I3D during pretraining \citep{albanie2020bsl1k}; our pretraining belongs to this family.

\paragraph{Multimodal and vision-language pretraining}
Contrastive pose--text pretraining on Spreadthesign (SignCLIP) yields no zero-shot recognition on ASL Citizen; fine-tuning reaches 46\% Rec@1 vs.\ 39\% from scratch, and 60\% with a linear classifier \citep{jiang2024signclip}.
Large-scale caption pretraining underpins Uni-Sign and its successors \citep{li2025unisign,fish2025geosign,pu2025sigma,pu2026lasign}, while MSLU scales to about 1.5M pose--text pairs including template-rendered isolated benchmarks such as WLASL \citep{zhou2025mslu}.
Because sentence supervision constitutes extra labelled sign data, these methods belong to Tier~1L or Tier~2.

\paragraph{What the controlled evidence establishes}
Controlled ablations establish two findings: sign-domain video helps when paired with a suitable objective \citep{sandoval2023self,wong2025signrep}, and supervised transfer from large labelled sign corpora improves WLASL2000 even across languages \citep{ovodov2025logos,batnasan2025head}.
A third pattern, that appearance-discarding targets (HOG or pose geometry) outperform pixel reconstruction, plausibly because pixel reconstruction spends capacity on signer appearance and background, is consistent across studies but not fully isolated, as \citet{sandoval2023self} vary backbones across objectives and SignRep adds regularisation terms \citep{wong2025signrep}.
Most controlled evidence is on WLASL.
On the official ASL Citizen split, prior controlled pretraining comparisons cover supervised WLASL2000 transfer in H\&HT \citep{batnasan2025head}, pose-based SignCLIP \citep{jiang2024signclip}, and SignDEG's comparison of geometric objectives and fine-tuning regimes \citep{hu2026signdino}.
Prior work lacks a controlled evaluation on ASL Citizen testing whether unlabelled, sign-specific pretraining improves over strong generic video initialisation under a fixed RGB architecture.

\subsection{Positioning of this work}\label{sec:rw-position}

Compared against the closest sign-pretrained RGB recognisers, our method differs as follows:
\begin{itemize}
\item \emph{SignRep} \citep{wong2025signrep} is the closest, sharing a Kinetics-initialised Hiera-B backbone, pose-derived targets, and RGB-only inference. However, we start from the Kinetics-400 action-fine-tuned checkpoint rather than Kinetics MAE, regress dense 2D MediaPipe heatmaps from \emph{unmasked} clips on four public datasets rather than compact pose priors from masked YouTube-SL-25 clips, and ablate the effect of excluding missing keypoints from the loss (which SignRep masks below 50\% confidence without ablating).
\item \emph{H\&HT} \citep{batnasan2025head} relies on supervised transfer from another labelled ASL dataset and requires MediaPipe crops at inference.
\item \emph{SignDEG} \citep{hu2026signdino} requires a detector at inference for its frozen DINOv3 crops and uses 3D WiLoR hand geometry rather than 2D MediaPipe heatmaps. Like our loss, it excludes long detector failures via a validity mask and assigns zero reliability weight to frames without valid WiLoR estimates. To our knowledge, SignDEG is the only prior work ablating detection-failure handling: removing the tracker filling short dropouts in its \emph{input-crop} pipeline lowers ASL Citizen Rec@1 from 70.4\% to 61\%, while its comparison of reliability-weighted vs.\ uniform target weights is limited to a frozen offline articulation probe rather than end-to-end recognition.
\item \emph{SignMAE} \citep{xie2026signmae} pretrains with hand-guided masked reconstruction on WLASL and fuses a keypoint-heatmap encoder at inference rather than discarding pose after pretraining.
\end{itemize}
SignReGraph \citep{vu2026signregraph}, the strongest prior Tier~1 model on ASL Citizen, is skeleton-based and applies \emph{masking} at the input rather than the loss (Section~\ref{sec:rw-arch}), without stating how missing or low-confidence keypoints are treated.
Overall, our sign-specific pretraining corpus (Section~\ref{sec:setup-data}) is one to two orders of magnitude smaller than the web corpora behind SignRep, SHuBERT, and SignDEG (Section~\ref{sec:rw-data}).
Because our model differs from published baselines in backbone, initialisation, input length, and training recipe, our controlled ablations (Section~\ref{sec:results}) isolate pretraining and masking within one fixed architecture, complementing the cross-paper comparisons.

\section{Method}\label{sec:architecture}

\subsection{Overview}\label{sec:method-overview}

\begin{figure}[pos=!htbp]
    \centering
    \includegraphics[width=\linewidth]{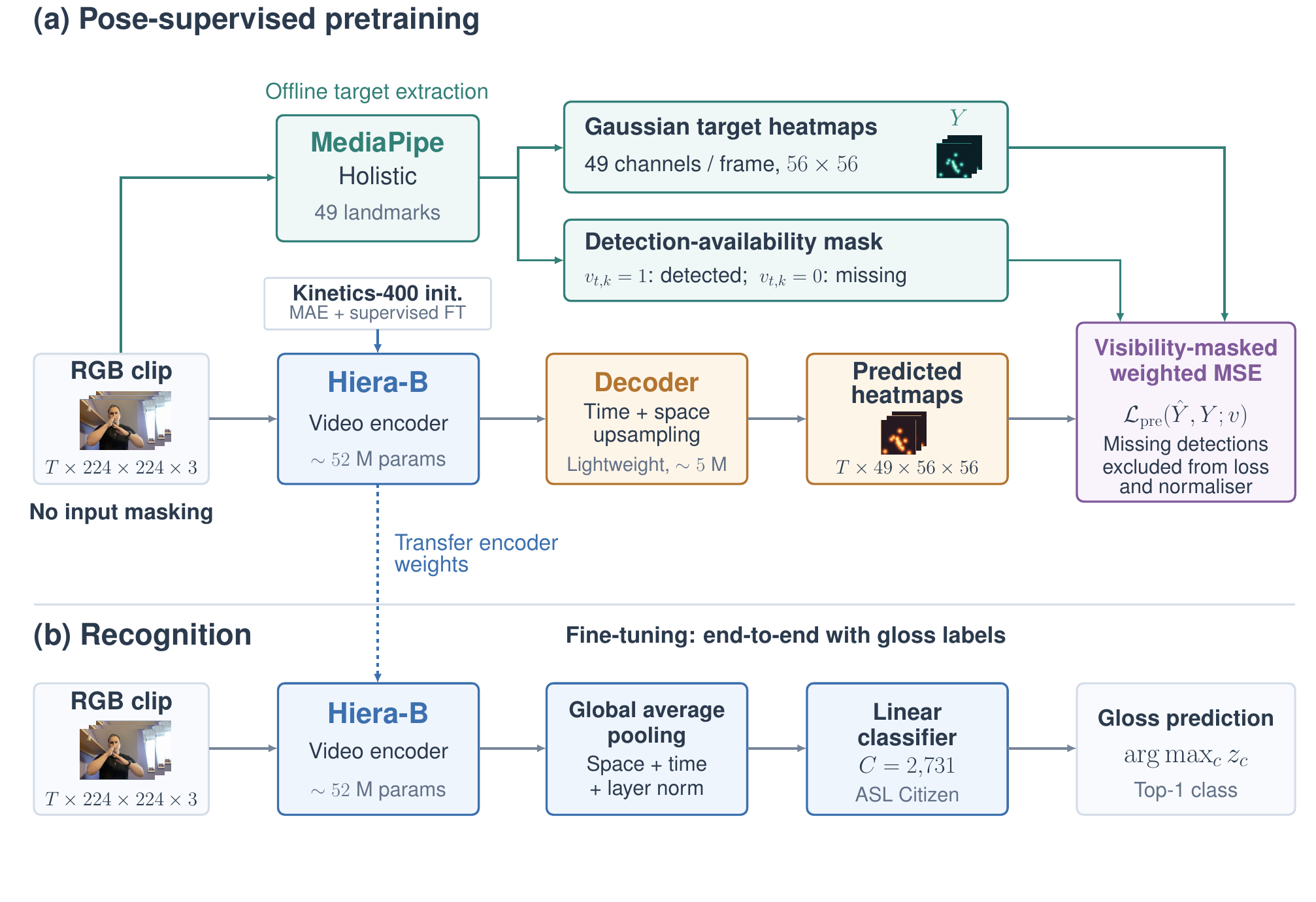}
    \caption{Overview of SuperVISOR. (a) During pose-supervised pretraining, unlabelled RGB video clips are processed by MediaPipe Holistic to extract 49 hand and body landmarks, which are converted into Gaussian target heatmaps and detection-availability masks. A Hiera-B video encoder and lightweight decoder predict heatmaps, and the model is optimised using a visibility-masked weighted mean squared error (MSE) loss. (b) For sign language recognition, the pretrained Hiera-B encoder is transferred and fine-tuned end-to-end using gloss labels. Global average pooling and a linear classifier produce the final gloss predictions. Skipping (a) and fine-tuning the Kinetics-400 encoder directly gives VISOR.}
    \label{fig:pose_supervised_pretraining}
\end{figure}

VISOR is a Hiera-B encoder with a linear classification head, fine-tuned directly from Kinetics-400. SuperVISOR inserts a pose-supervised pretraining stage before that fine-tuning, so it is trained in two stages that share one video encoder (Fig.~\ref{fig:pose_supervised_pretraining}).
In the first stage, the encoder is paired with a lightweight decoder and trained without sign labels to regress dense heatmaps of body, hand, and face keypoints extracted offline with MediaPipe Holistic.
In the second stage, the decoder is discarded, a linear classification head is appended to the pooled encoder representation, and the entire network is fine-tuned end-to-end on the labelled training split of the target dataset (ASL Citizen in the main experiments).
At inference SuperVISOR receives RGB frames only: both the pose estimator and decoder are removed, so it is identical to VISOR at test time and pretraining adds no parameters and no latency.

\subsection{Video encoder}\label{sec:method-encoder}

The encoder is the base variant of Hiera \citep{ryali2023hiera} (Hiera-B; approximately 52M parameters), a hierarchical video transformer with four stages of 2, 3, 16, and 3 blocks.
A clip of $T$ RGB frames of $224 \times 224$ pixels is split into spatio-temporal patches of $2 \times 4 \times 4$ (time $\times$ height $\times$ width) by a 3D convolution with a $3 \times 7 \times 7$ kernel, giving a grid of $T/2 \times 56 \times 56$ tokens with 96 channels.
Each of the first three stage transitions halves both spatial dimensions and doubles the channel width, so the last stage operates on a $T/2 \times 7 \times 7$ grid with 768 channels; temporal resolution is not reduced after patch embedding.
The first two stages restrict attention to local mask units of $1 \times 8 \times 8$ tokens, and the last two stages use global attention.

\begin{figure}[pos=!htbp]
    \centering
    \includegraphics[width=\linewidth]{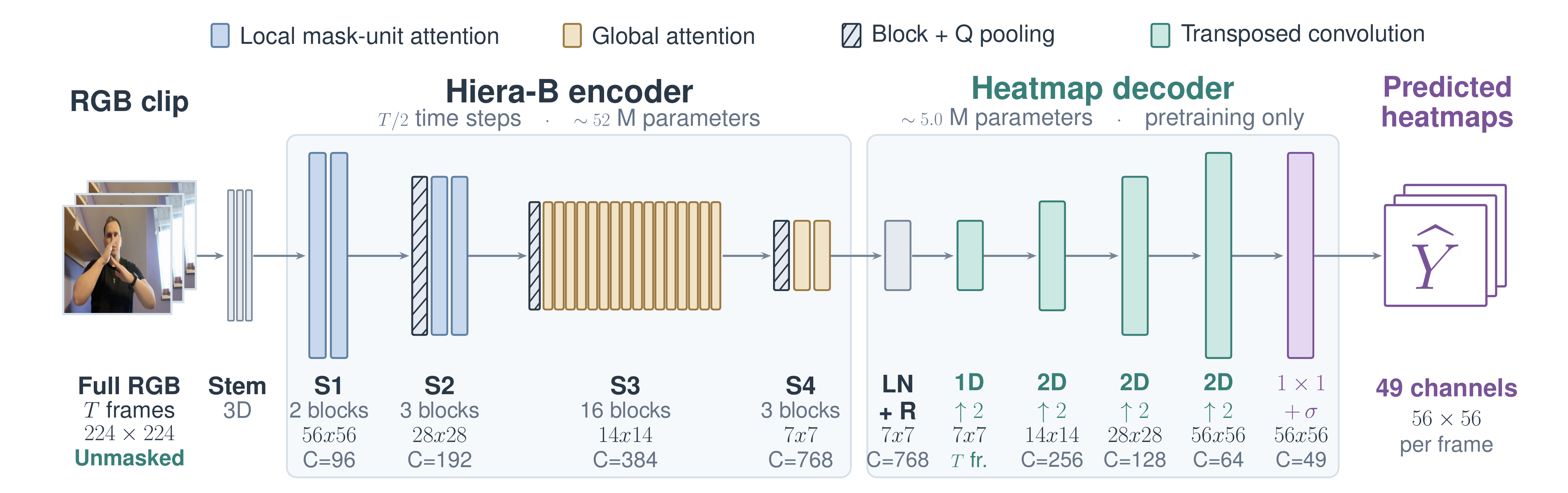}
    \caption{Architecture of the Hiera-B video encoder and lightweight heatmap decoder used during SuperVISOR's pose-supervised pretraining. VISOR uses the encoder alone.}
    \label{fig:hiera_architecture}
\end{figure}

The encoder is initialised from the public \texttt{hiera\_base\_16x224} checkpoint released by \citet{ryali2023hiera},\footnote{Available at \url{https://dl.fbaipublicfiles.com/hiera/hiera_base_16x224.pth}.} which was MAE-pretrained on Kinetics-400 and then fine-tuned on Kinetics-400 action labels on 16-frame clips, involving no sign supervision.
Hiera separates spatial and temporal positional embeddings; because the patch temporal stride is 2, the checkpoint provides 8 temporal embeddings.
For an input of $T \in \{32, 48, 64\}$ frames, these are linearly interpolated to $T/2 \in \{16, 24, 32\}$ positions before sign training, while spatial embeddings are kept unchanged (Fig.~\ref{fig:hiera_architecture}).

\subsection{Pretraining targets}\label{sec:pretraining}

For every frame, MediaPipe Holistic (version 0.10.21, configured in static image mode with a minimum detection confidence of 0.5 and model complexity 2) extracts landmarks for the body, both hands, and the face.
We retain $K = 49$ landmarks: 21 per hand (42 total), both elbows, both shoulders, and three facial landmarks (nose tip and left and right eyes).
During pretraining, each frame is resized directly to $224 \times 224$ pixels without cropping; because MediaPipe returns coordinates normalised to frame dimensions, the landmarks map directly onto the $56 \times 56$ stage-1 token grid without further transformation.
For landmark $k$ in frame $t$, the target heatmap $Y_{t,k} \in [0,1]^{56 \times 56}$ is an isotropic Gaussian with peak 1 and $\sigma = 2$ heatmap pixels centred at the continuous mapped coordinate; out-of-bounds predictions outside $[0, 1]$ are not clipped, allowing their Gaussian tails to spill naturally into boundary activations.

Because MediaPipe does not always return every landmark (e.g., during occlusion or fast motion), we define a binary visibility indicator $v_{t,k} \in \{0, 1\}$ (recording detection availability rather than physical visibility) independently per keypoint: $v_{t,k} = 0$ if landmark $k$ in frame $t$ defaults to $(0, 0)$ due to an unassigned detection, and $v_{t,k} = 1$ otherwise.
MediaPipe's built-in visibility scores are ignored.

\subsection{Decoder}\label{sec:method-decoder}

The lightweight decoder (about 5.0M parameters; Fig.~\ref{fig:hiera_architecture}) maps final encoder tokens back to a heatmap per frame.
Tokens are layer-normalised and restored from Hiera's unrolled mask-unit attention layout to canonical $T/2 \times 7 \times 7 \times 768$ spatio-temporal raster order via \texttt{undo\_windowing}.
A transposed 1D convolution along time (kernel 2, stride 2) recovers $T$ frames, followed by three transposed 2D convolutions (kernel 4, stride 2, padding 1; 256, 128, and 64 channels, each with batch normalisation and ReLU) upsampling spatial resolution from $7 \times 7$ to $56 \times 56$.
A $1 \times 1$ convolution and sigmoid produce the $K = 49$ predicted heatmaps $\hat{Y}_{t,k} \in [0, 1]^{56 \times 56}$.

\subsection{Pretraining objective}\label{sec:method-loss}

\begin{figure}[pos=!htbp]
    \centering
    \includegraphics[width=\textwidth]{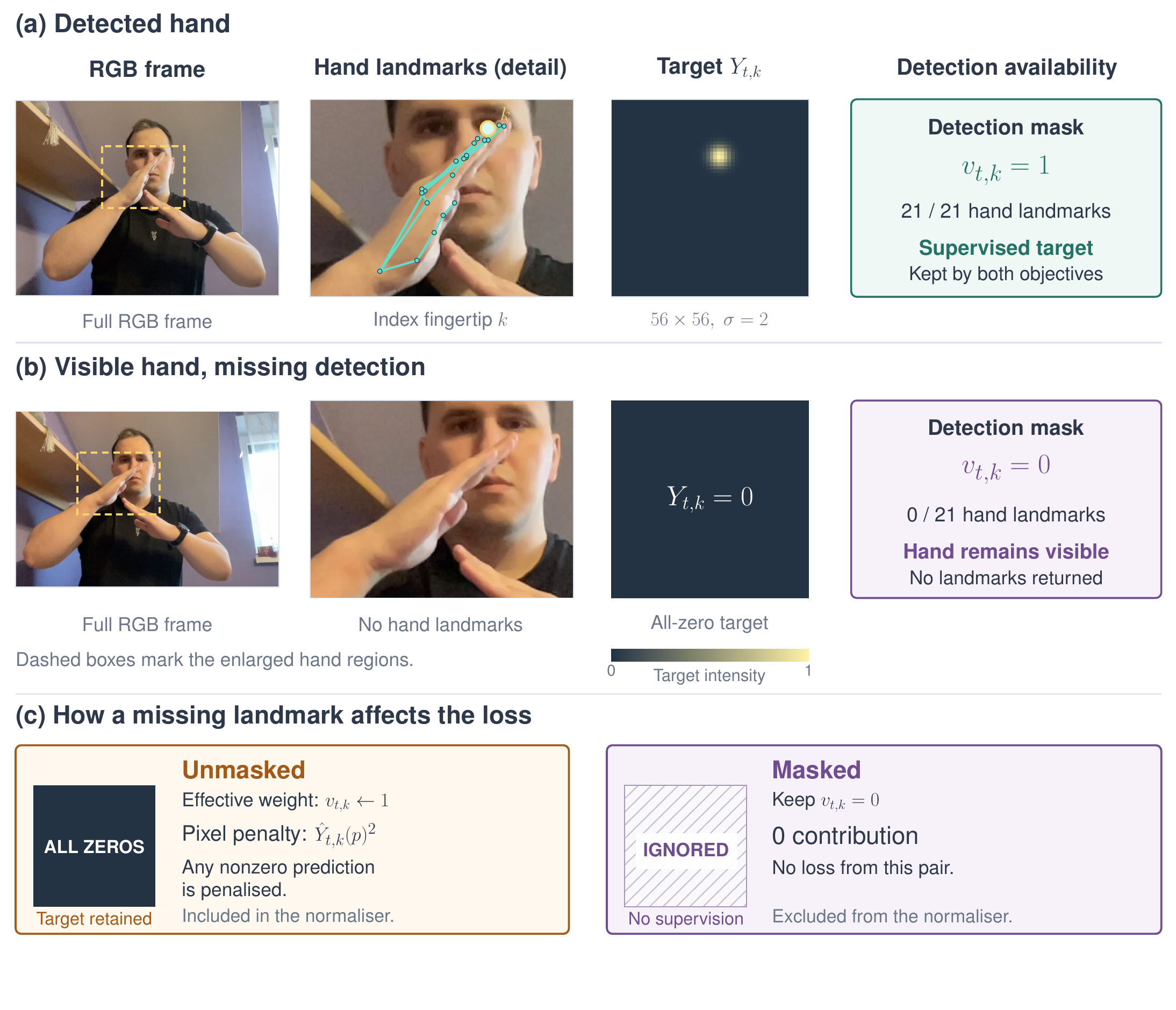}
    \caption{Effect of missing hand detections on pose-supervised pretraining.}
    \label{fig:hand_detection_masking}
\end{figure}

The decoder output is compared with the targets over a local mini-batch of $B$ clips by a weighted mean squared error restricted to visible landmarks:
\begin{equation}
\mathcal{L}_{\mathrm{pre}} = \frac{1}{|\Omega|\, V} \sum_{b=1}^{B} \sum_{t=1}^{T} \sum_{k=1}^{K} v_{b,t,k} \sum_{p \in \Omega} w_{b,t,k}(p) \left( \hat{Y}_{b,t,k}(p) - Y_{b,t,k}(p) \right)^{2},
\qquad
w_{b,t,k}(p) = 1 + \alpha Y_{b,t,k}(p),
\label{eq:masked-wmse}
\end{equation}
where $\Omega$ is the $56 \times 56$ spatial grid, $\hat{Y}_{b,t,k}(p)$ and $Y_{b,t,k}(p)$ are the predicted and target activations for clip $b$, frame $t$, and landmark $k$ at $p \in \Omega$, $v_{b,t,k} \in \{0, 1\}$ is the visibility indicator from Section~\ref{sec:pretraining}, and $V = \sum_{b=1}^{B} \sum_{t=1}^{T} \sum_{k=1}^{K} v_{b,t,k}$ is the number of detected landmark--frame pairs in the local mini-batch (with $\mathcal{L}_{\mathrm{pre}} = 0$ if $V = 0$).
The foreground factor $\alpha = 10$ weights squared error continuously in proportion to Gaussian intensity so background zeros do not dominate training and the decoder prioritises peak localisation.
Gradients are averaged across GPUs via distributed data parallelism (Fig.~\ref{fig:hand_detection_masking}).

In the \emph{unmasked} ablation ($v_{b,t,k} = 1$ for all $b, t, k$, so $V = B T K$), any landmark missed by MediaPipe, for instance under motion blur or hand-over-hand occlusion, produces an all-zero map $Y_{b,t,k} = \mathbf{0}$ with uniform weight $w_{b,t,k}(p) = 1$, penalising the network whenever it predicts a visible hand at its true location.
In the \emph{visibility-masked} variant used by the SuperVISOR, undetected landmarks are excluded from both numerator and normaliser of Eq.~\eqref{eq:masked-wmse}.
The mask removes only missing detections; false detections, such as assigning one hand to both hand slots, still produce valid targets.

Unlike masked autoencoders \citep{tong2022videomae,ryali2023hiera}, the encoder always processes complete, unmasked RGB clips during sign-domain pretraining, although pretraining and fine-tuning differ in resizing, geometric augmentation, and mixing (Sections~\ref{sec:pretraining} and~\ref{sec:setup-augmentation}).
The term ``masked'' in this paper refers strictly to the loss, not to the input.

\subsection{Classification head and fine-tuning objective}\label{sec:method-head}

For fine-tuning, the final encoder tokens are averaged over all spatio-temporal positions, passed through the encoder's final layer normalisation, and mapped by a linear layer to the $C = 2{,}731$ glosses of ASL Citizen ($C = 2{,}000$ for WLASL2000 and $C = 1{,}573$ for WLASL1573).
The network is trained with soft-target cross-entropy:
\begin{equation}
\mathcal{L}_{\mathrm{ft}} = - \sum_{c=1}^{C} \tilde{q}_{c} \log \operatorname{softmax}(\mathbf{z})_{c},
\qquad
\tilde{q} = \lambda\, q^{(i)} + (1 - \lambda)\, q^{(j)},
\qquad
q^{(i)} = (1 - \varepsilon)\, \mathbf{e}_{y_i} + \frac{\varepsilon}{C}\mathbf{1},
\label{eq:ft-loss}
\end{equation}
where $\mathbf{z} \in \mathbb{R}^{C}$ are the logits for a MixUp input $\lambda x_i + (1 - \lambda) x_j$ formed from two training clips $x_i$ and $x_j$ with labels $y_i$ and $y_j$, $\lambda \sim \mathrm{Beta}(0.8, 0.8)$, $\mathbf{e}_{y}$ is the one-hot vector of class $y$, $\mathbf{1}$ is the all-ones vector, and $\varepsilon = 0.1$ is the label-smoothing factor.

\section{Experimental setup}\label{sec:augmentation}

\subsection{Datasets}\label{sec:setup-data}

\paragraph{Pretraining corpus}
Pretraining uses the unlabelled video streams of four public sign language datasets: all splits of LSA64 \citep{ronchetti2016lsa64} and RWTH-PHOENIX-Weather~2014T \citep{camgoz2018neural}, the official training split of ASL Citizen \citep{desai2023asl}, and WLASL2000 \citep{li2020word} (all splits when targeting ASL Citizen, or the training split only when targeting WLASL).
In both configurations, validation and test splits of the target evaluation benchmark are strictly excluded from all training stages to prevent data leakage, reserving validation splits solely for checkpoint selection and test splits for final evaluation.
This yields 71,278 clips (58.93 hours) for the ASL Citizen target and 64,484 clips (54.45 hours) for the WLASL target (Table~\ref{tab:pretrain-corpus}), with no additional video collected.
The corpus spans three sign languages, isolated and continuous broadcast signing, and diverse acquisition domains from web clips and home webcams to laboratory recordings and television broadcasts (Section~\ref{sec:rw-data}).

\begin{table}[pos=!htbp]
\centering
\caption{Datasets comprising the pretraining corpora. To prevent data leakage, the WLASL2000 validation and test splits are excluded when pretraining the WLASL-targeted model. Only the listed splits are used, without labels.}\label{tab:pretrain-corpus}
\footnotesize
\setlength{\tabcolsep}{4pt}
\begin{tabularx}{\textwidth}{@{}Ylllrr@{}}
\toprule
Dataset & Language & Modality & Splits used & Usable clips & Duration \\
\midrule
LSA64 \citep{ronchetti2016lsa64} & LSA & Isolated & All & 3,200 & 1.89\,h \\
RWTH-PHOENIX-Weather~2014T \citep{camgoz2018neural} & DGS & Continuous & All (train, dev, test) & 6,841 & 10.71\,h \\
ASL Citizen \citep{desai2023asl} & ASL & Isolated & Train split only & 40,154 & 32.17\,h \\
\midrule
\multicolumn{6}{@{}l}{\emph{WLASL2000 inclusion depends on the target downstream task:}} \\
WLASL2000 (ASL Citizen target) & ASL & Isolated & All splits & 21,083 & 14.16\,h \\
WLASL2000 (WLASL target) & ASL & Isolated & Train split only & 14,289 & 9.68\,h \\
\midrule
\textbf{Total (ASL Citizen target)} & --- & --- & --- & \textbf{71,278} & \textbf{58.93\,h} \\
\textbf{Total (WLASL target)} & --- & --- & --- & \textbf{64,484} & \textbf{54.45\,h} \\
\bottomrule
\end{tabularx}
\end{table}

\paragraph{Landmark visibility and coverage}
To quantify missing detections, Table~\ref{tab:mask-coverage} reports the percentage of valid, non-zero coordinates ($v_{t,k} = 1$) returned by MediaPipe Holistic per dataset, alongside the held-out ASL Citizen validation split used for checkpoint selection (Section~\ref{sec:setup-impl}).
Face (3 landmarks) and upper-body pose (4 landmarks) achieve at least 99.6\% availability in every dataset, concentrating missing detections almost exclusively in the hands.
Across the ASL Citizen-targeted corpus, only 42.66\% of individual hand keypoints are valid (31.53\% in ASL Citizen to 66.18\% in PHOENIX-2014T), with a pronounced right-hand asymmetry across isolated corpora (e.g., 96.13\% vs.\ 27.20\% in LSA64, and 58.25\% vs.\ 39.79\% in full WLASL2000), likely reflecting right-handed signers performing one-handed signs and hands resting at clip boundaries (unverified by annotation).
Overall, valid supervision across all $K = 49$ channels occurs in only 50.82\% (ASL Citizen target) and 50.30\% (WLASL target) of landmark--frame pairs, meaning an unmasked objective regresses all-zero targets for roughly half of all pairs.

\begin{table}[pos=!htbp]
\centering
\caption{Percentage of valid, non-zero landmark detections ($v_{t,k} = 1$) extracted via MediaPipe Holistic. The upper blocks represent the pretraining corpora; totals are frame-weighted over the corpus. The ASL Citizen validation split is not part of the corpus and is used only to select the pretraining checkpoint.}\label{tab:mask-coverage}
\footnotesize
\setlength{\tabcolsep}{4pt}
\begin{adjustbox}{max width=\textwidth}\begin{tabular}{@{}l r r r r r r r@{}}
\toprule
Dataset & Frames & Face (3) & Body (4) & Left hand (21) & Right hand (21) & Hands (42) & All (49) \\
\midrule
ASL Citizen (train) & 3,462,848 & 99.70\% & 99.70\% & 27.25\% & 35.81\% & 31.53\% & 41.27\% \\
LSA64 & 408,900 & 99.98\% & 99.98\% & 27.20\% & 96.13\% & 61.66\% & 67.14\% \\
PHOENIX-2014T & 963,664 & 100.00\% & 100.00\% & 64.04\% & 68.32\% & 66.18\% & 71.01\% \\
\midrule
\multicolumn{8}{@{}l}{\emph{WLASL2000 inclusion depends on the target downstream task:}} \\
WLASL2000 (ASL Citizen target; all splits) & 1,274,493 & 99.59\% & 99.59\% & 39.79\% & 58.25\% & 49.02\% & 56.24\% \\
WLASL2000 (WLASL target; train split only) & 871,126 & 99.58\% & 99.58\% & 38.88\% & 57.13\% & 48.01\% & 55.37\% \\
\midrule
\textbf{Corpus total (ASL Citizen target)} & \textbf{6,109,905} & \textbf{99.74\%} & \textbf{99.74\%} & \textbf{35.67\%} & \textbf{49.66\%} & \textbf{42.66\%} & \textbf{50.82\%} \\
\textbf{Corpus total (WLASL target)} & \textbf{5,706,538} & \textbf{99.75\%} & \textbf{99.75\%} & \textbf{35.23\%} & \textbf{48.88\%} & \textbf{42.06\%} & \textbf{50.30\%} \\
\midrule
\multicolumn{8}{@{}l}{\emph{Held out (checkpoint selection only; not included in the totals)}} \\
ASL Citizen (val) & 897,608 & 99.92\% & 99.92\% & 25.97\% & 35.85\% & 30.91\% & 40.77\% \\
\bottomrule
\end{tabular}\end{adjustbox}
\end{table}

\paragraph{ASL Citizen}
Fine-tuning and evaluation use the official v1 split of ASL Citizen \citep{desai2023asl}: 2,731 signs across 40,154 training, 10,304 validation, and 32,941 test videos from 35, 6, and 11 signers, respectively.
Validation and test signers are disjoint from ASL Citizen training signers; potential signer overlap with external pretraining datasets has not been verified (Section~\ref{sec:discussion}).

\paragraph{WLASL2000}
As a supplementary benchmark we use WLASL2000 with its original split and labels \citep{li2020word}.
Because some linked videos are no longer online (Section~\ref{sec:rw-data}), we obtained a complete copy directly from the maintainers: all 2,878 official test videos (covering 1,999 of 2,000 glosses) are evaluated without skipping any sample.
Unlike ASL Citizen, the WLASL split is not signer-disjoint (Section~\ref{sec:rw-data}).

\paragraph{WLASL1573}
To examine label-induced error on WLASL2000, we also evaluate on WLASL1573 \citep{batnasan2025head}, which applies the revised glosses of \citet{neidle2022wlasl} and retains the 1,573 classes having at least one training and one test sample.
Using the released split files,\footnote{\url{https://github.com/ganzobtn/slr_vit/tree/main/videomaev2/datas/finetune/wlasl_boston/wlasl_1573}, commit \texttt{271cf48}, accessed November 2026.} WLASL1573 contains 12,656 training, 3,497 validation, and 2,660 test videos.
Every retained video remains in its original WLASL2000 split while 1,633 training, 419 validation, and 218 test videos are removed; the 1,573 classes span 1,946 original glosses (merging videos from multiple original glosses into 455 classes and splitting 267 original glosses across classes), with 1,518 classes appearing in validation.

\subsection{Evaluation metrics}\label{sec:setup-metrics}

Following \citet{desai2023asl}, we report recall at rank $k$:
\begin{equation}
\mathrm{Rec@}k = \frac{1}{N} \sum_{i=1}^{N} \mathbb{1}\!\left[ y_i \in \mathcal{T}_k(\mathbf{z}_i) \right],
\label{eq:reck}
\end{equation}
where $N$ is the number of test videos, $y_i$ is the gloss of video $i$, $\mathbf{z}_i$ are its class scores, $\mathcal{T}_k(\mathbf{z}_i)$ is the set of the $k$ highest-scoring glosses, and $\mathbb{1}[\cdot]$ is the indicator function.
Computed over all test videos, Rec@$k$ equals per-instance (P-I) top-$k$ accuracy.
We report $k = 1, \dots, 5$ on ASL Citizen and additionally $k = 10$ on WLASL.
For WLASL we also report customary unweighted per-class (P-C) accuracy across classes $\mathcal{C}$ with $N_c \ge 1$ test videos:
\begin{equation}
\mathrm{Rec@}k_{\mathrm{PC}} = \frac{1}{|\mathcal{C}|} \sum_{c \in \mathcal{C}} \frac{1}{N_c} \sum_{i:\, y_i = c} \mathbb{1}\!\left[ y_i \in \mathcal{T}_k(\mathbf{z}_i) \right].
\label{eq:reck-pc}
\end{equation}

\subsection{Temporal sampling}\label{sec:setup-sampling}

During both pretraining and fine-tuning, each clip is sampled with a temporal stride $s$ drawn uniformly at random from $\{s \in \{1, 2, 3\} \mid N \ge T \cdot s\}$, where $N$ is the raw frame count and $T$ is the target clip length, and a starting frame drawn uniformly from $[0, N - T \cdot s]$.
Videos shorter than $T$ frames ($N < T$) are resampled via discrete nearest-integer indices ($\lfloor \mathrm{linspace}(0, N - 1, T) \rceil$), repeating frames without continuous temporal blending.
During pretraining, video frames and pre-extracted MediaPipe landmarks share the exact same discrete index sequence, guaranteeing strict 1:1 alignment. Target heatmaps and binary visibility indicators $v_{t,k}$ are computed post-sampling directly from the coordinates of the selected frames. Because resampling operates purely in discrete index space, missing detections encoded as $(0, 0)$ are never blended with valid coordinates: if a sampled frame lacks a detection for landmark $k$, its target heatmap is identically zero and $v_{t,k} = 0$, preventing spurious phantom landmarks.

\subsection{Data augmentation}\label{sec:setup-augmentation}

\paragraph{Pretraining}
Only photometric augmentations are applied so keypoint targets require no geometric transform: with probability 0.8, brightness, contrast, and saturation vary by up to $\pm 20\%$ and hue by up to $\pm 10\%$; independently, clips convert to greyscale ($p = 0.2$) and colour-invert ($p = 0.1$).
Parameters are sampled once per clip and applied identically across all frames to prevent temporal flicker.

\paragraph{Fine-tuning}
The photometric augmentations above are combined with spatial augmentations: shorter side resized to 256 pixels, random $224 \times 224$ crop, horizontal flip ($p = 0.5$), random affine transform ($p = 0.8$; $\pm 10\%$ translation per axis, $\pm 10^{\circ}$ shear, $\pm 10^{\circ}$ rotation), and MixUp ($\alpha = 0.8$; Section~\ref{sec:method-head}).
All inputs are normalised with per-channel mean 0.45 and standard deviation 0.225 (matching the Kinetics checkpoint).

\subsection{Inference protocol}\label{sec:setup-inference}

At inference, one clip of $T$ frames is extracted from the centre of each video with stride 2 if $N \ge 2T$ and stride 1 otherwise (uniform discrete resampling if $N < T$).
Frames are resized to shorter side 256 pixels, centre-cropped to $224 \times 224$, and normalised as in training.
No multi-crop or other test-time augmentation is used, and the prediction is the ranking of the class scores of this single clip.

\subsection{Implementation details}\label{sec:setup-impl}

\paragraph{Pretraining}
The encoder and decoder are trained for 50 epochs with a total batch size of 32 across GPUs, using AdamW ($\beta_1 = 0.9$, $\beta_2 = 0.999$, $\epsilon = 10^{-8}$, weight decay $10^{-4}$) in FP32 precision.
Learning rates are $10^{-5}$ for the encoder and $10^{-4}$ for the decoder, with 10\% linear warm-up followed by cosine decay to zero and gradient norm clipping at 1.

\paragraph{Fine-tuning}
The network is fine-tuned for 60 epochs on ASL Citizen with a total batch size of 32 across GPUs, using the same AdamW, FP32, and cosine settings without gradient clipping, and learning rates of $5 \times 10^{-5}$ (encoder) and $5 \times 10^{-4}$ (classification head).

\paragraph{Fine-tuning on WLASL}
Both WLASL runs start from SuperVisor pretrained on the WLASL-targeted corpus (Table~\ref{tab:pretrain-corpus}) and fine-tuned on ASL Citizen, where it achieves 84.51\% Rec@1 (compared with 84.93\% when pretraining includes all WLASL splits; Section~\ref{sec:res-topk}).
The classification head is replaced and fine-tuned on either WLASL2000 or WLASL1573 using the recipe above, so the two runs differ only in their label sets and the videos removed by WLASL1573.

\paragraph{Model selection}
Models are evaluated after every epoch on the held-out validation split, and the test split is never used for selection: pretraining selects the checkpoint with the lowest validation heatmap loss to initialise fine-tuning, whereas fine-tuning selects the checkpoint with the highest validation Rec@1 for final test evaluation.
Input lengths and pretraining variants were compared across separately trained models.

\paragraph{Hardware and training cost}
Experiments ran on four or eight NVIDIA RTX A6000 GPUs; Table~\ref{tab:train-cost} reports total GPU-hours (wall-clock time $\times$ GPU count).
SuperVISOR's pretraining required 672 GPU-hours (1,016 GPU-hours including fine-tuning), against indicative figures of 840 GPU-hours on four NVIDIA A100 GPUs for SignDEG and 1,344 GPU-hours on eight NVIDIA RTX A6000 GPUs for SHuBERT.

\begin{table}[width=.8\linewidth,pos=!htbp]
\caption{Training cost of each stage in GPU-hours (wall-clock hours multiplied by the number of GPUs used in the run). The Kinetics-400 checkpoint is public and its training cost is not included.}\label{tab:train-cost}
\begin{tabular*}{\tblwidth}{@{}LL@{}}
\toprule
Stage & GPU-hours \\
\midrule
SuperVISOR heatmap pretraining (50 epochs) & 672 \\
Fine-tuning, ASL Citizen (60 epochs) & 344 \\
Fine-tuning, WLASL2000 (from the ASL Citizen model) & 124 \\
Fine-tuning, WLASL1573 (from the ASL Citizen model) & 106 \\
\midrule
\textbf{SuperVISOR total (pretraining + ASL Citizen fine-tuning)} & \textbf{1,016} \\
\bottomrule
\end{tabular*}
\end{table}

\subsection{Protocol tier}\label{sec:setup-tier}

Following Section~\ref{sec:rw-data}, the ASL Citizen results of VISOR and SuperVISOR fall under Tier~1: evaluation uses the official split with a standalone network processing one RGB clip at inference, and neither the Kinetics-400 initialisation nor the unlabelled heatmap pretraining uses sign labels.
SuperVISOR's WLASL2000 result falls under Tier~1L because it adds intermediate supervised fine-tuning on the ASL Citizen training split, an in-language transfer across two public benchmarks without external web captions or extra video.
Our WLASL1573 result falls under Tier~3 due to its revised label space and reduced video set.

\section{Results}\label{sec:results}

Sections~\ref{sec:res-frames} to~\ref{sec:res-comparison} report Rec@$k$ on the ASL Citizen test split (32,941 videos), our primary benchmark; Section~\ref{sec:res-wlasl} adds a supplementary evaluation on WLASL.

\subsection{Temporal input length}\label{sec:res-frames}

We first compared 32, 48, and 64 input frames by interpolating the temporal positional embeddings of the Kinetics-400 checkpoint from 8 to 16, 24, and 32 positions (Section~\ref{sec:method-encoder}) and fine-tuning directly without sign-specific pretraining, i.e. VISOR at each input length (Table~\ref{tab:number_of_frames}).
The 48-frame input gave the highest Rec@1, 82.91\%, against 81.98\% for 32 frames and 82.54\% for 64 frames.
Test Rec@1 therefore stays within a narrow 0.93-point spread across 32 to 64 frames, and the 0.37-point difference between 48 and 64 frames is not conclusive.
This comparison includes no native 16-frame control and was tested only VISOR not for SuperVISOR.
We adopt $T = 48$ for VISOR and SuperVISOR in all subsequent experiments.

\begin{table}[width=.6\linewidth,pos=!htbp]
\caption{Effect of the temporal input length on VISOR (ASL Citizen; official split, test set). Rec@1 is per-instance top-1 accuracy (\%). The temporal positional embeddings of the Kinetics-400 checkpoint are interpolated to the given length, fine-tuned without sign-specific pretraining.}\label{tab:number_of_frames}
\begin{tabular*}{\tblwidth}{@{}LL@{}}
\toprule
Input length (frames) & Rec@1 (\%) \\
\midrule
32 & 81.98 \\
48 & \textbf{82.91} \\
64 & 82.54 \\
\bottomrule
\end{tabular*}
\end{table}

\subsection{Pretraining ablation}\label{sec:res-ablation}

Table~\ref{tab:ablation} isolates pose-heatmap pretraining and visibility masking under an identical 48-frame Hiera-B architecture and fine-tuning recipe; the two pretrained runs also share the pretraining corpus and schedule and differ only in $v_{t,k}$ (Eq.~\ref{eq:masked-wmse}).
VISOR, fine-tuned directly from Kinetics-400, yields a strong baseline of 82.91\% Rec@1.
Unmasked heatmap regression ($v_{t,k} = 1$ everywhere) gives 83.13\% Rec@1 (+0.22 points; inconclusive in a single run, McNemar $p = 0.16$), consistent with all-zero penalties on undetected landmarks offsetting spatial articulator supervision (Section~\ref{sec:method-loss}; see Section~\ref{sec:discussion} for candidate mechanisms).
Adding the visibility mask gives SuperVISOR, raising Rec@1 to 84.93\%, 1.80 points above unmasked pretraining (approximately 593 additional correctly classified test videos; paired McNemar test: $b = 1500$, $c = 2093$, exact two-sided binomial $p = 4.22 \times 10^{-23}$) and 2.02 points above VISOR.

\begin{table}[width=.8\linewidth,pos=!htbp]
\caption{Pretraining ablation on ASL Citizen (official split, test set), 48 input frames, identical fine-tuning, one training run per configuration. Rec@$k$ is per-instance top-$k$ accuracy (\%). \emph{VISOR}: no sign-specific pretraining (same run as the 48-frame row of Table~\ref{tab:number_of_frames}). \emph{VISOR + Unmasked}: missing detections have all-zero targets and contribute to the loss. \emph{SuperVISOR}: missing detections are excluded from the loss (Eq.~\ref{eq:masked-wmse}).}\label{tab:ablation}
\begin{tabular*}{\tblwidth}{@{}LLL@{}}
\toprule
Model (pretraining before fine-tuning) & Rec@1 (\%) & Rec@5 (\%) \\
\midrule
VISOR (Kinetics-400 only) & 82.91 & 97.00 \\
VISOR + unmasked heatmap pretraining & 83.13 & 96.94 \\
SuperVISOR (masked heatmap pretraining) & \textbf{84.93} & \textbf{97.53} \\
\bottomrule
\end{tabular*}
\end{table}

\subsection{Top-$k$ accuracy of SuperVISOR}\label{sec:res-topk}

Table~\ref{tab:best_model} lists Rec@1 to Rec@5 for SuperVISOR (48 frames, masked heatmap pretraining).
Rec@2 reaches 94.08\% (+9.15 points over Rec@1) and Rec@5 reaches 97.53\%: of the 15.07\% of test videos misclassified at rank~1, roughly 60.7\% have the true gloss ranked second, and fewer than 2.5\% fall outside the top five.

\begin{table}[width=.6\linewidth,pos=!htbp]
\caption{Top-$k$ recognition accuracy of SuperVISOR (48 frames, heatmap pretraining with missing detections masked) on ASL Citizen (official split, test set, single model, single RGB clip). Rec@$k$ is per-instance top-$k$ accuracy (\%).}\label{tab:best_model}
\begin{tabular*}{\tblwidth}{@{}LL@{}}
\toprule
Metric & Value (\%) \\
\midrule
Rec@1 & 84.93 \\
Rec@2 & 94.08 \\
Rec@3 & 96.35 \\
Rec@4 & 97.08 \\
Rec@5 & 97.53 \\
\bottomrule
\end{tabular*}
\end{table}

\subsection{Comparison with published state-of-the-art}\label{sec:res-comparison}

Table~\ref{tab:sota-aslc} situates VISOR and SuperVISOR alongside published results on the official ASL Citizen v1 split.
Within Tier~1, the strongest prior model is the unpretrained joint stream of SignReGraph at 82.31\% Rec@1 and 96.84\% Rec@5, a skeleton graph network requiring a pose estimator at inference \citep{vu2026signregraph}; other pose models reach 60--74\% without pretraining \citep{desai2023asl,mo2025improving,lascar2026poet} and 75.72\% with YouTube-ASL MAE pretraining \citep{mo2025improving}.
The strongest prior Tier~1 RGB model is SignRep at 81.37\% Rec@1 and 96.11\% Rec@5 \citep{wong2025signrep}, which shares the Hiera-B backbone but starts from Kinetics MAE without supervised Kinetics fine-tuning (Section~\ref{sec:method-encoder}), pretrains on YouTube-SL-25, and fine-tunes on 64-frame clips with an auxiliary loss.
Crucially, VISOR (82.91\% Rec@1; Table~\ref{tab:ablation}) already exceeds SignReGraph's joint stream by 0.60 points and SignRep by 1.54 points prior to any sign-specific pretraining.
SuperVISOR adds a further 2.02 points, reaching 84.93\% Rec@1 and 97.53\% Rec@5, 2.62 and 0.69 points above SignReGraph's joint stream (approximately 863 additional correctly recognised test videos at rank~1), 3.56 and 1.42 points above SignRep, and 5.83 points above generically pretrained ViT-B (79.10\%; \citealp{batnasan2025head}).

Descriptively across tiers, SuperVISOR, a standalone Tier~1 model surpasses not only the strongest Tier~1L model, H\&HT-B/32 (81.72\% Rec@1, 96.73\% Rec@5; \citealp{batnasan2025head}), by 3.21 and 0.80 points without supervised WLASL2000 pretraining or test-time MediaPipe cropping, but also the strongest Tier~2 result, SignReGraph's two-stream joint--bone ensemble (84.05\% Rec@1, 97.30\% Rec@5; \citealp{vu2026signregraph}), by 0.88 and 0.23 points without ensembling or a pose estimator at inference

Cross-paper differences reflect the combined effects of backbone, temporal sampling, augmentation, and pretraining, so this comparison does not by itself isolate our pretraining contribution (measured in Section~\ref{sec:res-ablation}).
Taken together, in a single run, SuperVISOR, a detector-free RGB transformer pretrained with visibility-masked heatmap regression gives the highest Tier~1 accuracy reported to date on ASL Citizen; sharing a tier does not imply an identical training protocol or compute budget (Section~\ref{sec:rw-data}).

\begin{table*}[pos=!tbp]
\centering
\caption{Isolated sign recognition on ASL Citizen (official v1 split, 2,731 signs, signer-disjoint test set). Rec@1 and Rec@5 are per-instance top-1 and top-5 accuracy (\%); results reported as two-decimal fractions in the original papers are shown $\times 100$. Tiers are defined in Section~\ref{sec:rw-data}. K400: Kinetics-400; UH: UnlabeledHybrid; YT-ASL: YouTube-ASL; YT-SL-25: YouTube-SL-25; SSL: self-supervised; sup.: supervised with labels; FT: fine-tuning; fr.: frames. $^{\dagger}$Preprint, not peer-reviewed at the time of writing. $^{\ddagger}$Retrained by the authors of the cited paper. NR: not reported.}\label{tab:sota-aslc}
\footnotesize
\setlength{\tabcolsep}{4pt}
\begin{tabularx}{\textwidth}{@{}P{0.33\textwidth}lYrr@{}}
\toprule
Method & Input & Pretraining / protocol note & Rec@1 & Rec@5 \\
\midrule
\multicolumn{5}{@{}l}{\emph{Tier 1: single model, single modality, no extra labelled sign data}} \\
\textbf{SuperVISOR (ours, Hiera-B, 48 fr.)} & RGB & K400 MAE + FT $\rightarrow$ 4 sign datasets (masked heatmaps, SSL) & \textbf{84.93} & \textbf{97.53} \\
VISOR (ours, Hiera-B, 48 fr.) & RGB & K400 MAE + FT (no sign pretraining) & 82.91 & 97.00 \\
SignReGraph, joint \citep{vu2026signregraph} & Pose & none (trained from scratch) & 82.31 & 96.84 \\
SignRep \citep{wong2025signrep} & RGB & Kinetics MAE $\rightarrow$ YT-SL-25 (SSL) & 81.37 & 96.11 \\
ViT-B, 32 fr.$^{\ddagger}$ \citep{batnasan2025head} & RGB & K400 $\rightarrow$ UH & 79.10 & 95.89 \\
SignReGraph, bone \citep{vu2026signregraph} & Pose & none (trained from scratch) & 79.00 & 95.59 \\
MS-MAE \citep{mo2025improving} & Pose & YT-ASL (SSL) & 75.72 & 93.31 \\
PoET \citep{lascar2026poet} & Pose & none & 73.54 & 92.62 \\
ST-GCN++$^{\ddagger}$ \citep{mo2025improving} & Pose & none & 70.67 & 90.72 \\
SignDEG, full FT$^{\dagger}$ \citep{hu2026signdino} & RGB crops & DINOv3 $\rightarrow$ YT-ASL (SSL + WiLoR geometry targets) & 70.4 & 89 \\
SignDEG, LoRA$^{\dagger}$ \citep{hu2026signdino} & RGB crops & DINOv3 $\rightarrow$ YT-ASL (SSL + WiLoR geometry targets) & 67 & 88 \\
I3D \citep{desai2023asl} & RGB & not stated & 63.10 & 86.09 \\
ST-GCN \citep{desai2023asl} & Pose & none & 59.52 & 82.68 \\
\midrule
\multicolumn{5}{@{}l}{\emph{Tier 1L: single model, single modality, single clip (unless noted); extra labelled sign data}} \\
H\&HT-B/32 \citep{batnasan2025head} & RGB composite & K400 $\rightarrow$ UH $\rightarrow$ WLASL2000 (sup.) & 81.72 & 96.73 \\
ViT-B, 32 fr.$^{\ddagger}$ \citep{batnasan2025head} & RGB & K400 $\rightarrow$ UH $\rightarrow$ WLASL2000 (sup.) & 81.21 & 96.44 \\
SignSeek$^{\dagger}$ \citep{asasi2026signseek} & Pose & 5 labelled corpora (sup.\ contrastive) & 74.7 & 94.0 \\
SignCLIP, FT + linear \citep{jiang2024signclip} & Pose & Spreadthesign (sign--text) & 60 & 84 \\
\midrule
\multicolumn{5}{@{}l}{\emph{Tier 2: ensembles, multi-crop testing or several modalities at inference}} \\
SignReGraph, joint + bone \citep{vu2026signregraph} & Pose & none; two-stream ensemble & 84.05 & 97.30 \\
SHuBERT, LoRA \citep{gueuwou2025shubert} & RGB crops + pose & YT-ASL (SSL) & 65 & 87 \\
\midrule
\multicolumn{5}{@{}l}{\emph{Tier 3/4: modified or undetermined protocol (not ranked)}} \\
Multi-scale TCN \citep{lea2026bootstrapping} & Pose & 70/15/15 re-split, ideal handedness (T3) & 74 & 91 \\
PoseFormer \citep{vandendriessche2025representing} & Pose & split not stated (T4) & 75.1 & 93.2 \\
SignBart \citep{nguyen2025signbart} & Pose & validation split (T3) & 75.22 & NR \\
SignSeek$^{\dagger}$ \citep{asasi2026signseek} & Pose & zero-shot retrieval (T3) & 57.66 & 86.67 \\
\bottomrule
\end{tabularx}
\end{table*}

\subsection{Supplementary evaluation on WLASL2000 and WLASL1573}\label{sec:res-wlasl}

Because most earlier ISLR work reports WLASL2000, we also evaluate on WLASL2000 and relabelled WLASL1573 (Section~\ref{sec:setup-data}), starting from SuperVISOR with WLASL-targeted pretraining, fine tuned on ASL Citizen (Section~\ref{sec:setup-impl}; Table~\ref{tab:wlasl}).

\begin{table}[width=.8\linewidth,pos=!htbp]
\caption{Supplementary results of SuperVISOR on WLASL; single model, single RGB clip of 48 frames, one training run each. Rec@$k$ in \%. P-I: per-instance; P-C: per-class. WLASL2000: original labels, complete official test split (2,878 videos, 1,999 glosses present). WLASL1573: relabelled variant of \citet{batnasan2025head} (2,660 test videos, 1,573 classes). Both runs share the same ASL Citizen initialisation and differ in the label set and the 218 removed test videos.}\label{tab:wlasl}
\begin{tabular*}{\tblwidth}{@{}LLLLL@{}}
\toprule
Metric & WLASL2000, P-I & WLASL2000, P-C & WLASL1573, P-I & WLASL1573, P-C \\
\midrule
Rec@1 & 62.86 & 60.11 & 86.24 & 83.62 \\
Rec@2 & 81.62 & 79.81 & 92.97 & 91.72 \\
Rec@3 & 87.98 & 86.69 & 95.45 & 94.57 \\
Rec@4 & 90.55 & 89.42 & 96.35 & 95.60 \\
Rec@5 & 92.08 & 91.11 & 96.84 & 96.19 \\
Rec@10 & 95.14 & 94.77 & 97.86 & 97.39 \\
\bottomrule
\end{tabular*}
\end{table}

\subsubsection{WLASL2000}
On the complete official test split, SuperVISOR reaches 62.86\% P-I and 60.11\% P-C Rec@1 (1,809 of 2,878 videos), 92.08\% Rec@5, and 95.14\% Rec@10, placing it in Tier~1L of Table~\ref{tab:sota-wlasl}:
\begin{itemize}
\item Among RGB models trained with ASL Citizen labels it is, to our knowledge, the strongest single-clip result: 1.05 points above single-crop H\&HT-Q/32 (61.81\%) and level with its three-crop result (62.82\%, one test video), without MediaPipe crops at inference \citep{batnasan2025head}.
\item Results ranked above it either use larger or different labelled resources, with Logos co-training (66.82\%) adding Russian Sign Language and AUTSL \citep{ovodov2025logos}, while LA-Sign, Sigma, and Geo-Sign (63.64--64.73\%) pretrain pose models with YouTube-ASL captions \citep{fish2025geosign,pu2025sigma,pu2026lasign}, or lie within 0.13 points (about 4 videos), nnamely 10-clip SignReGraph-bone (62.99\%; \citealp{vu2026signregraph}) and SlovoExt-pretrained MViTv2-S (62.89\%; \citealp{kvanchiani2024training}). SuperVISOR uses about 54.5 hours of unlabelled sign video (Table~\ref{tab:pretrain-corpus}) and the labels of one further public dataset.
\item With one model and one RGB clip, SuperVISOR exceeds seven of nine Tier~2 entries and every Tier~1 entry except SignDEG. These cross-tier comparisons are descriptive only (Section~\ref{sec:rw-data}), as our model uses extra labels that Tier~1 entries do not.
\end{itemize}

\afterpage{\begingroup
\sffamily\footnotesize
\setlength{\tabcolsep}{4pt}
\begin{xltabular}{\textwidth}{@{}P{0.30\textwidth}lYrr@{}}
\caption{Isolated sign recognition on WLASL2000 (original split and labels, 2,000 glosses, unless marked in the Tier 3/4 block). P-I and P-C denote per-instance and per-class top-1 accuracy (\%). Abbreviations as in Table~\ref{tab:sota-aslc}; RSL: Russian Sign Language; ASL Cit.: ASL Citizen. Tier~1 and Tier~1L results use a single model, a single modality and (unless noted) a single clip and differ in the use of extra labelled sign data; Tier~2 results use ensembles, multi-crop testing or several modalities at inference (Section~\ref{sec:rw-data}). In the Tier 3/4 block, T3 rows use relabelled or re-split data (WLASL1573: 1,573 relabelled classes; 1,535 classes); T4 rows have an undetermined or conflicting protocol (PhonSSM states the official split in the text, whereas its public repository re-splits the data with 8,634 test samples vs.\ the official 2,878). $^{\dagger}$Preprint. $^{\ddagger}$Retrained by the authors of the cited paper.  $^{\ast}$Trained and evaluated on an incomplete copy of WLASL2000, because some videos are no longer available online: about 13,500 of 14,289 training, 3,850 of 3,916 validation and 2,761 of 2,878 test videos (personal communication from the authors, November 2026).}\label{tab:sota-wlasl}\\
\toprule
Method & Input & Pretraining / extra data & P-I & P-C \\
\midrule
\endfirsthead
\toprule
Method & Input & Pretraining / extra data & P-I & P-C \\
\midrule
\endhead
\bottomrule
\endfoot
\bottomrule
\endlastfoot
\multicolumn{5}{@{}l}{\emph{Tier 1: single model, single modality, single clip; no extra labelled sign data}} \\*
SignDEG, full FT$^{\ast\dagger}$ \citep{hu2026signdino} & RGB crops & DINOv3 $\rightarrow$ YT-ASL (SSL + WiLoR geometry targets) & 68.5 & 65.9 \\
SignDEG, LoRA$^{\ast\dagger}$ \citep{hu2026signdino} & RGB crops & DINOv3 $\rightarrow$ YT-ASL (SSL + WiLoR geometry targets) & 66.9 & 64.2 \\
SignRep \citep{wong2025signrep} & RGB & Kinetics MAE $\rightarrow$ YT-SL-25 (SSL) & 61.05 & 58.89 \\
MViTv2-S$^{\ddagger}$ \citep{ovodov2025logos} & RGB & K400 & 60.88 & NR \\
LCC \citep{wong2023lcc} & Pose & none & 59.38 & 56.57 \\
MS-MAE \citep{mo2025improving} & Pose & YT-ASL (SSL) & 56.95 & NR \\
StepNet, RGB \citep{shen2024stepnet} & RGB & not stated & 56.89 & 54.54 \\
MASA \citep{zhao2024masa} & Pose & SSL on train splits & 49.06 & 46.91 \\
SignBERT+ \citep{hu2023signbertplus} & Pose & SSL on train splits + other corpora & 48.85 & 46.37 \\
PoET \citep{lascar2026poet} & Pose & none & 48.78 & 46.06 \\
BEST \citep{zhao2023best} & Pose & SSL on train splits & 46.25 & 43.52 \\
ViT-B, 32 fr. \citep{batnasan2025head} & RGB & K400 $\rightarrow$ UH & 41.80 & 37.08 \\
I3D \citep{li2020word} & RGB & Kinetics & 32.48 & NR \\
\midrule
\multicolumn{5}{@{}l}{\emph{Tier 1L: single model, single modality, single clip; extra labelled sign data}} \\
Logos co-training \citep{ovodov2025logos} & RGB & Logos + AUTSL (sup.) & 66.82 & NR \\
LA-Sign$^{\dagger}$ \citep{pu2026lasign} & Pose & YT-ASL (caption, Uni-Sign stage 1) & 64.73 & 62.41 \\
Sigma$^{\dagger}$ \citep{pu2025sigma} & Pose & YT-ASL (sign--text) & 64.54 & 62.28 \\
Geo-Sign \citep{fish2025geosign} & Pose & YT-ASL (caption, Uni-Sign weights) & 63.64 & 61.89 \\
SignReGraph, bone \citep{vu2026signregraph} & Pose & ASL Cit.\ (sup.); 10-clip & 62.99 & 59.56 \\
MViTv2-S \citep{kvanchiani2024training} & RGB & MaskFeat $\rightarrow$ SlovoExt (sup.) & 62.89 & NR \\
\textbf{SuperVISOR (ours, Hiera-B, 48 fr.)} & RGB & K400 MAE + FT $\rightarrow$ 4 sign datasets (SSL) $\rightarrow$ ASL Cit.\ (sup.) & 62.86 & 60.11 \\
H\&HT-Q/32, 1-crop \citep{batnasan2025head} & RGB composite & K400 $\rightarrow$ UH $\rightarrow$ ASL Cit.\ (sup.) & 61.81 & 59.09 \\
SignReGraph, joint \citep{vu2026signregraph} & Pose & ASL Cit.\ (sup.); 10-clip & 61.67 & 58.22 \\
ViT-B, 32 fr.$^{\ddagger}$ \citep{batnasan2025head} & RGB & K400 $\rightarrow$ UH $\rightarrow$ ASL Cit.\ (sup.) & 58.90 & 56.30 \\
Swin-T \citep{novopoltsev2023finetuning} & RGB & RSL $\rightarrow$ AUTSL (sup.) & 58.51 & 56.00 \\
SignSeek$^{\dagger}$ \citep{asasi2026signseek} & Pose & 5 labelled corpora (sup.\ contrastive) & 56.65 & 53.64 \\
MSLU \citep{zhou2025mslu} & Pose & SL-1.5M (sign--text) & 56.29 & 53.29 \\
\midrule
\multicolumn{5}{@{}l}{\emph{Tier 2: ensembles, multi-crop testing or several modalities at inference}} \\
SignReGraph, joint + bone \citep{vu2026signregraph} & Pose & ASL Cit.\ (sup.); two-stream ensemble & 64.56 & 61.17 \\
Uni-Sign \citep{li2025unisign} & Pose + RGB & YT-ASL (caption) & 63.52 & 61.32 \\
H\&HT-Q/32, 3-crop \citep{batnasan2025head} & RGB composite & K400 $\rightarrow$ UH $\rightarrow$ ASL Cit.\ (sup.) & 62.82 & 60.01 \\
CCL-SLR \citep{wu2025ccl} & RGB + pose & SSL on train splits & 62.20 & 58.80 \\
NLA-SLR, 3-crop \citep{zuo2023nla} & RGB + keypoints & K400 $\rightarrow$ SLR data & 61.26 & 58.31 \\
StepNet, RGB + flow \citep{shen2024stepnet} & RGB + flow & not stated & 61.17 & 58.43 \\
SignMAE \citep{xie2026signmae} & RGB + keypoints & K400 $\rightarrow$ WLASL (SSL) & 60.95 & 58.29 \\
SHuBERT, LoRA \citep{gueuwou2025shubert} & RGB crops + pose & YT-ASL (SSL) & 60.90 & 58.01 \\
SAM-SLR-v2, 5-crop \citep{jiang2021samv2} & RGB + pose + flow & K400 $\rightarrow$ SLR500 (sup.) & 59.39 & 56.63 \\
\midrule
\multicolumn{5}{@{}l}{\emph{Tier 3/4: modified or undetermined protocol}} \\
\textbf{SuperVISOR (ours, Hiera-B, 48 fr.)} & RGB & WLASL1573 (T3); 4 sign datasets (SSL) $\rightarrow$ ASL Cit.\ (sup.) & 86.24 & 83.62 \\
H\&HT-Q/32 \citep{batnasan2025head} & RGB composite & WLASL1573 (T3); K400 $\rightarrow$ UH $\rightarrow$ ASL Cit.\ (sup.) & 82.41 & 79.25 \\
ViT-B, 32 fr.$^{\ddagger}$ \citep{batnasan2025head} & RGB & WLASL1573 (T3); K400 $\rightarrow$ UH $\rightarrow$ ASL Cit.\ (sup.) & 79.14 & 75.62 \\
MaskFeat \citep{sandoval2023self} & RGB & 1,535 classes (T3) & 79.02 & NR \\
VKNet-64 (NLA-SLR)$^{\ddagger}$ \citep{batnasan2025head} & RGB + keypoints & WLASL1573 (T3); K400 & 77.63 & 73.63 \\
PhonSSM$^{\dagger}$ \citep{cheng2026phonssm} & Pose & conflicting split (T4) & 72.08 & NR \\
SignBart \citep{nguyen2025signbart} & Pose & split not stated (T4) & 68.00 & NR \\
YOLO-Act \citep{alzahrani2025yoloact} & RGB & 60/20/20 split stated (T3) & 67.07 & 64.59 \\
\end{xltabular}
\endgroup}

Across the other tiers in Table~\ref{tab:sota-wlasl}, the highest Tier~1 numbers come from SignDEG \citep{hu2026signdino}, while among peer-reviewed Tier~1 methods SignRep \citep{wong2025signrep} and Kinetics-pretrained MViTv2-S \citep{ovodov2025logos} lie within 0.2 points of each other; in Tier~2, the strongest results are the SignReGraph ensemble \citep{vu2026signregraph} and Uni-Sign \citep{li2025unisign}.
We do not report WLASL2000 without ASL Citizen supervision.

Because evaluated test-video counts are rarely reported (Section~\ref{sec:rw-data}), we contacted authors of Tier~1 models above 56\%.
The authors of SignRep, LCC \citep{wong2025signrep,wong2023lcc}, and MS-MAE \citep{mo2025improving} confirmed using all 2,878 official test videos obtained from the maintainers, whereas the authors of SignDEG confirmed evaluating on 2,761 test videos (Table~\ref{tab:sota-wlasl}); remaining entries are unverified.
Because missing test videos could shift accuracy in either direction, cross-paper comparisons on WLASL2000 retain this uncertainty.

Notably, ASL Citizen and WLASL2000 do not rank methods consistently: SignRep leads SignDEG by about 11 points on ASL Citizen but trails it by about 7 points on WLASL2000 \citep{wong2025signrep,hu2026signdino}, generic ViT-B drops from 79.10\% to 41.80\% \citep{batnasan2025head}, and MS-MAE drops from 75.72\% to 56.95\% \citep{mo2025improving}.
Possible explanations include ASL Citizen's more uniform webcam framing, WLASL's label noise and smaller per-gloss sample size, and potential overlap between YouTube pretraining corpora and web-sourced WLASL videos; none has been tested directly, so results on one benchmark should not be read as evidence about the other.

\subsubsection{WLASL1573}
On the relabelled variant, SuperVISOR, from the same ASL Citizen weights reaches 86.24\% P-I and 83.62\% P-C Rec@1 (2,294 of 2,660 videos) and 96.84\% P-I Rec@5.
This exceeds H\&HT-Q/32 (82.41\% P-I, 79.25\% P-C; \citealp{batnasan2025head}), the strongest previously reported result under the same ASL Citizen supervision, which additionally requires MediaPipe crops at inference, by 3.83 and 4.37 points.
This is a cross-paper comparison of single runs using the split files released by \citet{batnasan2025head} (who do not state test-video count or crop setting for WLASL1573); our margin over H\&HT-Q/32 grows from 1.05 points on original labels to 3.83 points on consistent labels, confirming transfer beyond ASL Citizen.

\subsubsection{Effect of the labels}
Starting from the same ASL Citizen initialisation (Section~\ref{sec:setup-impl}), replacing original glosses with consistent ones raises Rec@1 by 23.38 points P-I (62.86\% to 86.24\%) and 23.51 points P-C (60.11\% to 83.62\%).
Rank-1 error drops from 37.14\% to 13.76\%, close to our 15.07\% error on ASL Citizen, and the Rec@1--Rec@2 gap shrinks from 18.76 points (where half of WLASL2000 rank-1 errors, 540 of 1,069, place the labelled gloss second) to 6.73 points.
Because WLASL1573 removes 218 of 2,878 test videos (Section~\ref{sec:setup-data}), we decompose this 23.38-point gain into three components.
First, restricting evaluation of the WLASL2000 fine-tuned SuperVISOR to the 2,660 retained videos under original 2,000-class labels raises Rec@1 by only 0.82 points, from 62.86\% (1,809/2,878) to 63.68\% (1,694/2,660; Rec@5: 93.12\%).
Second, evaluating those same WLASL2000 predictions against the merged WLASL1573 target classes, without any retraining, immediately raises Rec@1 by 19.85 points to 83.53\% (2,222/2,660), confirming that most WLASL2000 errors stem from visually identical synonym glosses rather than visual misclassification.
Third, retraining on consistent WLASL1573 labels accounts for the remaining 2.71-point gain (83.53\% to 86.24\%) by removing conflicting supervision.
This overall gain aligns with other models under the same supervision (Table~\ref{tab:wlasl-relabel}), including +20.60 points for H\&HT-Q/32 and +20.24 points for ViT-B \citep{batnasan2025head}.

To test whether the gain depends on the model, we trained SignReGraph \citep{vu2026signregraph} on WLASL1573 using its authors' released code, hyperparameters, and ASL Citizen checkpoints, changing only the annotations: the WLASL1573 labels and video subset (Table~\ref{tab:wlasl-relabel}).
This setup reproduces the published WLASL2000 results of both streams and their ensemble within 0.04 points.
Across three random seeds on WLASL1573 (standard deviation $\le 0.41$ points, or $\le 0.55$ with one test clip), the joint and bone streams reach 79.45\% and 79.21\% P-I Rec@1 (74.40\% and 73.79\% P-C; gains of +17.78 and +16.22 points), and their score-level ensemble reaches 81.67\% (76.67\% P-C; +17.11 points).
Relabelling therefore lifts every model by 16.2 to 23.4 points, but unevenly, reversing model rankings: the bone stream leads SuperVISOR by 0.13 points on WLASL2000 yet trails it by 7.03 points on WLASL1573, and the two-stream ensemble shifts from +1.70 points ahead of SuperVISOR on WLASL2000 to 4.57 points behind on WLASL1573.

This comparison has limits: we retrained SignReGraph on WLASL1573 with the hyperparameters its authors tuned for WLASL2000, without retuning them, and its ensemble combines two networks against the single SuperVISOR network.
Testing SignReGraph on one clip rather than ten yields 79.32\%, 79.07\%, and 81.62\% (joint, bone, ensemble; within 0.14 points), so clip count does not explain the gap, and with one pose and one RGB model we do not attribute the shift to modality.

While WLASL2000 remains useful for historical comparison and large gaps remain informative, small margins of a few points on its original labels fall inside the noise floor induced by inconsistent glosses, making a relabelled variant a far more reliable gauge of visual recognition accuracy.

\begin{table}[width=.8\linewidth,pos=!htbp]
\caption{Per-instance Rec@1 (\%) of the same model on WLASL2000 (original labels) and on the relabelled WLASL1573 variant. In each row, both results start from the same initialisation, which includes supervised training on ASL Citizen for all methods except VKNet-64 (Kinetics-400 only). The WLASL2000 results of \citet{batnasan2025head} are single-crop; the crop setting of their WLASL1573 results is not stated. SignReGraph is tested on ten clips per video, following its authors' released code (one-clip results differ by at most 0.14 points, see text); its WLASL2000 results are those published by its authors, its WLASL1573 results are means of three runs with different seeds; joint + bone is the score-level ensemble of the two separately trained streams.}\label{tab:wlasl-relabel}
\begin{tabular*}{\tblwidth}{@{}LLLL@{}}
\toprule
Method & WLASL2000 & WLASL1573 & Gain \\
\midrule
\textbf{SuperVISOR, (ours, Hiera-B, 48 fr.)} & \textbf{62.86} & \textbf{86.24} & \textbf{+23.38} \\
H\&HT-Q/32 \citep{batnasan2025head} & 61.81 & 82.41 & +20.60 \\
SignReGraph, joint + bone & 64.56 & 81.67 & +17.11 \\
SignReGraph, joint & 61.67 & 79.45 & +17.78 \\
SignReGraph, bone & 62.99 & 79.21 & +16.22 \\
ViT-B, 32 fr. \citep{batnasan2025head} & 58.90 & 79.14 & +20.24 \\
VKNet-64 (NLA-SLR) \citep{batnasan2025head} & 61.05 & 77.63 & +16.58 \\
\bottomrule
\end{tabular*}
\end{table}

\section{Discussion}\label{sec:discussion}

\paragraph{Mechanisms underlying masked-loss gains}
Table~\ref{tab:ablation} isolates the end-to-end gain of a loss-masking practice used without quantitative ablation in prior ISLR pretraining methods (Section~\ref{sec:rw-position}), but does not separate three candidate mechanisms:
\begin{itemize}
\item \emph{Removal of false-negative supervision.} Hands can go undetected because they are off-frame, at rest, occluded, blurred, or missed despite being clearly visible; we did not measure how often each occurs. When a hand is present in the frame, unmasked supervision (Section~\ref{sec:method-loss}) forces the encoder--decoder pipeline to regress zero activation for it, potentially spending model capacity on predicting estimator failures rather than hand configuration.

\item \emph{Reweighting through the normaliser.} Masking changes the denominator of Eq.~\eqref{eq:masked-wmse} from $|\Omega| B T K$ to $|\Omega| V$, where $V \le B T K$ is the total number of retained landmark--frame pairs across the local mini-batch. Aggregating $V$ across the mini-batch rather than per clip keeps every visible target equally weighted without upweighting clips that have few detections, while mild batch-level fluctuations are absorbed by AdamW's adaptive scaling.

\item \emph{Teacher selection.} Restricting supervision to MediaPipe-tracked hands may filter out noisier frames, benefiting training through a cleaner target subset rather than solely by avoiding false-negative penalties.
\end{itemize}
A control that masks missing targets in the numerator while holding the normaliser fixed would separate the first two mechanisms, while Table~\ref{tab:mask-coverage} quantifies per-dataset target coverage.
Establishing whether the masked model localises hands better than MediaPipe on masked frames would additionally require independent manual annotation.

\paragraph{Scale and design of sign-specific pretraining}
Adding about 59 hours of unlabelled sign video (672 GPU-hours total; Table~\ref{tab:train-cost}), one to two orders of magnitude less than recent web-pretrained RGB models, yielded no measurable gain over VISOR until missing detections were masked from the loss as in SuperVISOR (Table~\ref{tab:ablation}).
Objective design therefore mattered more than pretraining scale, showing that web-scale pretraining is not an unavoidable cost of competitive detector-free RGB recognition on ASL Citizen.

Three caveats qualify this conclusion.
First, this modest scale applies strictly to the sign-specific stage on top of substantial Kinetics-400 pretraining, and because VISOR already exceeds prior Tier~1 results (Section~\ref{sec:res-comparison}), cross-paper margins cannot be attributed solely to our pretraining. Second, we did not vary corpus size or composition, leaving open whether larger corpora help further or how ASL Citizen-only pretraining compares under a matched compute budget.
Third, on WLASL2000 we report results only after intermediate ASL Citizen fine-tuning (Section~\ref{sec:res-wlasl}), whereas web-pretrained SignDEG leads Tier~1 without extra sign labels (though this comparison is not strictly conclusive, as SignDEG was trained and evaluated on an incomplete subset of WLASL2000).

\paragraph{Top-$k$ accuracy and benchmark recommendations}
SuperVISOR's Rec@5 of 97.53\% means a short list of five candidates almost always contains the true gloss, directly serving interactive dictionary look-up and potentially downstream language-model rescoring in continuous recognition or translation (untested here).
For WLASL2000, because URL decay and synonymous gloss collisions place small score margins within the label-noise floor (Sections~\ref{sec:rw-data} and~\ref{sec:res-wlasl}; Tables~\ref{tab:sota-wlasl} and~\ref{tab:wlasl-relabel}), we recommend reporting exact evaluated test-video counts alongside results on a relabelled variant such as WLASL1573.

\paragraph{Limitations}
\begin{itemize}
\item \emph{Dependence on MediaPipe.} Visibility masking removes missing detections but cannot correct false detections (Section~\ref{sec:method-loss}), and 2D heatmaps encode no depth.
\item \emph{Benchmark coverage.} The masking ablation was run on ASL Citizen only; WLASL2000 and WLASL1573 are single SuperVISOR runs with ASL Citizen supervision and no VISOR or unmasked controls. Moreover, WLASL1573 reflects one specific relabelling and is not interchangeable with other relabelled splits.
\end{itemize}

\paragraph{Future directions}
Priority next steps are a fixed-normaliser masking control, verification of cross-dataset signer disjointness, and ablating corpus size, per-dataset contributions, and masking sensitivity across additional benchmarks.
Architecturally, natural extensions include comparing dense heatmap regression against pixel reconstruction or compact pose priors under a matched backbone and corpus, as well as combining loss-masked heatmaps with input token masking or 3D/kinematic targets.

\section{Conclusion}\label{sec:conclusion}

We asked how much sign-specific pretraining an RGB-only isolated sign recogniser requires and what makes it effective.
Starting from VISOR, a Kinetics-400 Hiera-B recogniser (82.91\% Rec@1), pretraining to regress dense MediaPipe keypoint heatmaps on about 59 hours of unlabelled video from four existing datasets improved ASL Citizen accuracy only when missing landmark detections were masked from the loss. The resulting SuperVISOR reached 84.93\% Rec@1 and 97.53\% Rec@5 in a single run, whereas unmasked regression (83.13\%) brought no measurable gain.
In our setting, how the objective handles missing detections therefore mattered more than pretraining scale.

Using a single model, a single RGB clip, and no pose estimator at inference, SuperVISOR achieves the highest reported Tier~1 result on ASL Citizen, the strongest single-clip RGB result trained with ASL Citizen labels on the complete WLASL2000 test split (62.86\% Rec@1), and 86.24\%, highest reported in the literature, on relabelled WLASL1573 -- indicating that a 23.38-point portion of WLASL2000 error stems from inconsistent gloss labels rather than visual misclassification.

\printcredits

\section*{Declaration of generative AI and AI-assisted technologies in the writing process}
During the preparation of this work, the authors used OpenAI ChatGPT, Google Gemini and Anthropic Claude to improve language readability, summarise the literature and assist with graphic prototyping. After using these services, the authors reviewed and edited the content as needed and take full responsibility for the content of the published article.

\section*{Declaration of competing interest}
The authors declare that they have no known competing financial interests or personal relationships that could have appeared to influence the work reported in this paper.

\section*{Code and data availability}

All experiments in this study were conducted using publicly available datasets. 
No new primary data was generated. 

The source code supporting the findings of this work is currently being prepared for public release and will be made openly available in a public repository soon. This preprint will be updated with a direct link to the repository once the code is published.

\bibliographystyle{cas-model2-names}
\bibliography{bibliography}

\end{document}